\documentclass[runningheads]{llncs}
\usepackage[T1]{fontenc}
\usepackage{graphicx}
\usepackage{svg}
\usepackage{times}
\usepackage{latexsym}

\usepackage[T1]{fontenc}
\usepackage[utf8]{inputenc}

\usepackage{microtype}

\usepackage{inconsolata}

\usepackage{tikz}
\usepackage{pgfplots}
\usepackage{float} % figure to follow the paragraph

\pgfplotsset{compat=1.18} %for std plot
\usepgfplotslibrary{fillbetween}
\usepackage{url}
\usepackage{times}
\usepackage{latexsym}
\usepackage{graphicx}
\usepackage{subfigure}
\usepackage{booktabs}
\usepackage{multirow, multicol}
\usepackage{amsmath}
\usepackage{amssymb}

\usepackage[ruled, noend]{algorithm2e}
\usepackage{enumitem} 
\usepackage{makecell}
\usepackage{amsfonts}
\usepackage{CJK}
\usepackage{listings}
\usepgfplotslibrary{groupplots}
\usepackage[table]{xcolor}
\usepackage{comment}
\usepackage{tcolorbox}

\usepackage{longtable}

\usepackage{caption}
\usepackage{xcolor}
\definecolor{cVal}{HTML}{0072B2}   % Okabe--Ito blue

\definecolor{bblue}{HTML}{4F81BD}
\definecolor{rred}{HTML}{C0504D}
\definecolor{ggreen}{HTML}{9BBB59}
\definecolor{ppurple}{HTML}{9F4C7C}

\newcommand\citep[1]{\cite{#1}}
\newcommand\citet[1]{\cite{#1}}  

\usepackage{todonotes}

\usetikzlibrary{calc}

\pgfplotsset{
  every axis/.style={
    width=7cm,
    height=5cm,
    font=\small,
    line width=0.9pt,
    grid=both,
    major grid style={gray!15},
    minor grid style={gray!8},
    tick align=outside,
    tick style={ppurple},
    scaled ticks=false,
  }
}

\newcommand{\meanband}[5][solid]{%
  \addplot[name path=upper, draw=none] coordinates {#4};
  \addplot[name path=lower, draw=none] coordinates {#5};
  \addplot[#2!20, fill opacity=0.2, forget plot] fill between[of=upper and lower];
  \addplot[#2, thick, #1] coordinates {#3};
}
\definecolor{colContext}{RGB}{198, 218, 238}   %% muted steel blue  — regular tokens
\definecolor{colSpecial}{RGB}{248, 205, 182}   %% warm peach        — bracket tokens
\definecolor{colTarget} {RGB}{ 38,  57,  84}   %% deep navy         — masked token t_k
\definecolor{colSep}    {RGB}{182, 222, 204}   %% soft sage ggreen   — [SEP]
\definecolor{colCat}    {RGB}{216, 100,  68}   %% terracotta        — [CAT]
\definecolor{colText}   {RGB}{ 28,  38,  56}   %% near-ppurple text

\usepackage{pifont}
\newcommand{\cmark}{\ding{51}}
\newcommand{\xmark}{\textcolor{gray!50}{\ding{55}}}

\newcommand{\validator}{\textsc{validator}\xspace}

\begin{document}
\title{VALAA: Learning When to Trust Annotations in LLM-based Active Learning for Information Extraction}

\titlerunning{VALAA: Validating Annotations in LLM-based Active Learning}

\author{Salim Abdou Daoura \and Sondes Bannour Souihi \and Romaric Besançon \and Olivier Ferret}

\authorrunning{S. Abdou Daoura et al.}

\institute{Université Paris-Saclay, CEA, List, F-91120, Palaiseau, France\\
\email{\{salim.abdoudaoura,sondes.souihi,romaric.besancon,olivier.ferret\}@cea.fr}}

%\authorrunning{}
%\authorrunning{}
%\author{}
%\institute{}

\maketitle              % typeset the header of the contribution

\begin{abstract}

%Collecting high-quality labeled data remains a major bottleneck in building supervised models for various NLP tasks. Emerging LLM-based active learning is one promising approach to solve this problem. In this new paradigm, an LLM is used as an annotator in active learning frameworks, further reducing the need for human annotation. However, most attempts struggle with noisy labels generated by LLMs, leading to marginal performance improvement, especially in challenging tasks such as sequence labeling. To bridge this gap, we introduce a novel framework VALAA, which leverages LLM generation capabilities, helping to select annotations that are both informative and reliable. In the VALAA framework, LLM shortcomings are learned, thereby limiting performance degradation due to label noise. We further propose a systematic decomposition and analysis of label noise into four components that help understand how label noise hinders LLM-based active learning performance, and show that VALAA helps mitigate the different noise components. Finally, we conducted a comprehensive evaluation across two  widely  used  sequence labeling tasks, Named Entity Recognition (NER) and Event Detection (ED), spanning four datasets and three open-weight LLMs which demonstrate that our framework consistently outperforms previous LLM-based active learning frameworks.
Collecting high-quality labeled data remains a major bottleneck in training supervised NLP models. LLM-based Active Learning (AL) offers a promising approach to this problem by reducing the need for human annotation.
However, noisy labels generated by LLMs often limit performance gains, particularly on challenging tasks such as sequence labeling.
To address this issue, we introduce VALAA, a novel framework that helps select informative and reliable annotations and mitigate label noise.
%SONDES: peut être détailler un peu plus les contributions: 
%To address this, we propose VALAA (Validator-in-the-Loop for Active Annotation), a framework that learns an encoder-based validator to distinguish reliable from unreliable LLM annotations by jointly modeling span–label interactions and integrating LLM uncertainty signals. 
We further propose an in-depth analysis of the noise introduced by LLM annotations and show that VALAA effectively reduces the different types of noise.
We demonstrate that our framework 
%"consistently" 
outperforms previous LLM-based AL frameworks with a large-scale evaluation across two information extraction tasks, Named Entity Recognition and Event Detection, on four datasets and for three open-weight LLMs.

\end{abstract}

\section{Introduction}

%Active Learning (AL) is a machine learning paradigm that focuses on carefully selecting the most relevant and informative examples for training in order to maximize model performance while minimizing annotation costs \cite{10.1145/3472291, li2024survey, zhan2022comparativesurveydeepactive}. 
%More recently, and thanks to their rapidly growing performance, LLMs have been integrated into the AL loop as annotators in order to
%
%further reduce annotation costs% \cite{xia-etal-2025-selection, kholodna2024llms}.
%SONDES
Building high-performing supervised Natural Language Processing (NLP) models requires substantial amounts of high-quality labeled data, making annotation cost a persistent bottleneck across many tasks. Active Learning (AL) seeks to alleviate this burden by querying the most informative examples for annotation, thereby maximizing model performance while minimizing labeling effort \cite{10.1145/3472291,li2024survey,zhan2022comparativesurveydeepactive}. More recently, the emergence of Large Language Models (LLMs) has opened a new direction for AL: placing LLMs in the AL loop as annotators to reduce reliance on human oracles \cite{xia-etal-2025-selection,kholodna2024llms}. 

Even though the integration of LLMs in AL frameworks represents an important opportunity, the lack of reliability of their annotations \cite{gligoric-etal-2025-unconfident} maintains a substantial gap with human annotators, especially in challenging tasks such as sequence labeling in Information Extraction \cite{kholodna2024llms,10.1007/978-981-97-5501-1_30}. 
%To tackle this challenge, various approaches have emerged, adopting noisy label learning techniques that compensate for label noise \cite{zhang2023llmaaa, xiao-etal-2023-freeal}. 
%These approaches have proven to be a promising solution for handling unreliable annotations, but they offer only marginal performance gains in practice. One reason for this may be that they heavily rely on reweighting techniques \cite{ren2018learning, lidividemix} built upon an independent and identically distributed (i.i.d.) noise assumption, which LLM annotator errors do not satisfy \cite{ye2025calibrating, dunivin2026self}. Moreover, these approaches provide limited interpretability, as it is unclear how each annotation contributes to the training. 
%Building on the principles behind active learning, another line of work seeks to select annotations that satisfy a dual criterion of informativeness and reliability. \cite{rouzegar2024enhancing} attempt to use verbalized confidence scores produced by LLMs to select reliable examples. Though interesting, this approach relies on scores that are often uncalibrated \cite{xiongcan}. Furthermore, the determination of the decision threshold remains heuristic and task-dependent, making such methods difficult to deploy robustly in real-world scenarios.
To address this issue, several approaches have adopted noisy-label learning techniques to compensate for unreliable annotations \cite{zhang2023llmaaa,xiao-etal-2023-freeal}. While promising, these methods often rely on reweighting strategies \cite{ren2018learning,lidividemix} originally designed under the assumption of independently and identically distributed (i.i.d.) noise, which LLM annotation errors do not necessarily satisfy \cite{ye2025calibrating,dunivin2026self}. As a result, they often provide only limited improvements in practice. Another line of work attempts to estimate annotation reliability directly from LLM confidence scores \cite{rouzegar2024enhancing}. Although interesting, these approaches rely on verbalized confidence scores that are frequently uncalibrated \cite{xiongcan}. In addition, the choice of decision thresholds is often heuristic and task-dependent, making these methods difficult to generalize across settings.
 
%To overcome these limitations, we hypothesize that automatically learning from LLM outputs to select reliable annotations offers a more effective and interpretable solution. To this end, we design the \validator, an encoder model that learns hidden representations from both LLM annotations and uncertainty scores and is trained to select reliable annotations.
%LLM outputs are a straightforward means of access to LLMs' capabilities. 
%Since the \validator takes advantage of the encoders' representation capabilities and allows transfer learning between the Pretained Language Model (PLM)  and the \validator, further enriching representations. Moreover, we propose a comprehensive decomposition of noise into four components to gain a better understanding of the factors that hinder AL performance. We refer to \textbf{noise accumulation} as the evolution of the proportion of noise over AL rounds.
%
%Since the \validator relies on an encoder model of the same type as the the Pretained Language Model (PLM) trained for the specific target task, it can also benefit from an enriched representation by transferring the weights from the PLM. 
%SONDES
To overcome these limitations, we hypothesize that patterns in LLM outputs can be learned to identify annotations reliable enough to train a pretrained language model (PLM) for a target task. To this end, we introduce the \validator, an encoder-based model trained to distinguish reliable from unreliable LLM-generated annotations.
%Moreover, we propose a comprehensive decomposition of noise into four components to gain a better understanding of the factors that hinder AL performance. We refer to \textbf{noise accumulation} as the evolution of the proportion of noise over AL rounds.

%Overall, we propose the \validator in the Loop for Active Annotation (\textbf{VALAA}) framework as shown in Figure \ref{valaa_framework} : 
%the \validator is initially trained to differentiate between reliable and unreliable annotations from the LLM, using a small initial human-labeled set; then, at each active learning loop, selected samples are annotated by the LLM, along with self-assessed confidence scores and this output is then filtered using the \validator and reliable annotations are added to the training set. 

%SONDES
Building on this hypothesis, we propose the \validator\ in the Loop for Active Annotation (\textbf{VALAA}) framework, illustrated in Figure~\ref{fig:training_loop}. VALAA initially trains the \validator\ using the small human-labeled seed set typically required by LLM-based AL frameworks. In each AL round, the LLM annotates the queried samples and the \validator filters the resulting annotations. Only annotations predicted to be reliable are added to the training set. The code, prompts, and additional implementation details are available at\url{https://github.com/sabdoudaoura/VALAA/}
%\url{https://anonymous.4open.science/r/VALAA-E6D2/} 

To further assess the performance of our framework and the impact of the annotation noise introduced by the LLM in an LLM-based AL loop, we conduct a systematic analysis of LLM annotation errors, decomposing the noise into four components. We then track the proportion of noisy annotations across AL rounds to quantify \textbf{noise accumulation}. 
%
%Specifically, we annotate a small initial labeled set with a LLM to get a comprehensive view of its capabilities. We then train the \validator to differentiate between reliable and unreliable annotations. At each learning loop, we select samples for annotation using standard acquisition strategies, prompt the LLM to output annotations and self-assessed confidence scores. The output is then evaluated using the \validator and reliable annotations are added to the training set. 
%
Our main contributions can be summarized as: 

\begin{itemize}
    \item We introduce the \validator in the Loop for Active Annotation (VALAA) framework that uses a supervised validator to identify reliable LLM-generated annotations and reduces annotation noise accumulation during AL.
    
    \item We systematically analyze LLM annotation noise along four dimensions, \textit{Semantic confusion}, \textit{Boundary instability}, \textit{Entity omission}, and \textit{Spurious entity}, and show that VALAA helps limit noise accumulation over AL rounds.
    
    \item We conduct a large-scale evaluation of VALAA on two common sequence labeling tasks, Named Entity Recognition (NER) and Event Detection (ED), across four datasets and three open-weight LLMs of different sizes, showing its effectiveness and generalizability.
\end{itemize}

\section{Related Work}

AL is a widely studied paradigm that aims to reduce annotation costs through advanced sample selection strategies and uncertainty-based query methods \cite{10.1145/3472291,NEURIPS2024_72de9826,li2024survey}. Recent advances in LLMs, particularly their strong generalization capabilities and rich built-in knowledge, have encouraged their integration into AL pipelines, either during the sampling stage or as automatic annotators, to reduce labeling effort further  \cite{azeemi-etal-2026-language,xia-etal-2025-selection,10.1162/TACL.a.63}. 
Pioneering work in this direction, such as  \citep{kholodna2024llms}, explored the use of LLMs as annotators for NER tasks. Their approach relies on inter-annotator agreement to select the most suitable LLM annotator, but results fall short of the baseline. 
%The approach relies heavily on LLM annotations and is thus subject to LLM annotation shortcomings.
%SONDES
More generally, methods that rely directly on LLM-generated annotations remain highly sensitive to annotation errors produced by the LLM itself.
To address this issue, \citet{rouzegar2024enhancing} proposed using verbalized confidence scores from LLMs to estimate annotation reliability and to complement missing annotations with human-annotated data. However, these approaches either still rely heavily on human annotators or fall significantly short of target performance.
Other works focus on improving annotation quality indirectly. For example, APE \citep{qian-etal-2024-ape} iteratively selects informative few-shot examples to construct better prompts for the LLM annotator. More recently, approaches such as \cite{xiao-etal-2023-freeal,zhang2023llmaaa} incorporated popular noise-learning techniques \cite{lidividemix} and automatic reweighting strategies \cite{ren2018learning} to learn from noisy LLM annotations. While promising, these methods remain fundamentally noisy supervised learning approaches rather than fully integrated AL frameworks. In addition, they provide limited interpretability regarding how annotation reliability affects the training process. With VALAA, we conversely choose to identify erroneous annotations more explicitly; this simultaneously prevents noise accumulation through filtering and enables the characterization of their nature. 
Another important limitation is that many existing approaches rely on large, proprietary LLMs, raising concerns related to reproducibility, privacy, and security in real-world settings. More recently, \cite{Qi_Yang_Lu_Guo_Enticott_Liu_Du_2026} proposed a Mixture of LLMs in the Loop approach combined with annotation discrepancy and negative learning to identify unreliable annotations. 
%This dual approach further reduces the gap between LLM-based and human annotation techniques. Unfortunately, the approach focuses on text classification and involves the use of several LLMs. 
%SONDES
Although effective, the approach focuses on text classification and requires the simultaneous use of multiple LLMs, which increases system complexity and computational cost.

\section{VALAA Active Learning Framework}

%\begin{figure}[t]
 %   \centering
    %\includegraphics[width=\textwidth]{Figures/VALAA.drawio2}
  %  \includesvg[width=\textwidth]{Figures/VALAA.svg}
   % \caption{Detailed VALAA Active Learning process.}
    %\label{fig:training_loop}
%\end{figure}

\begin{figure}[t]
  \centering
  \includegraphics[width=\textwidth]{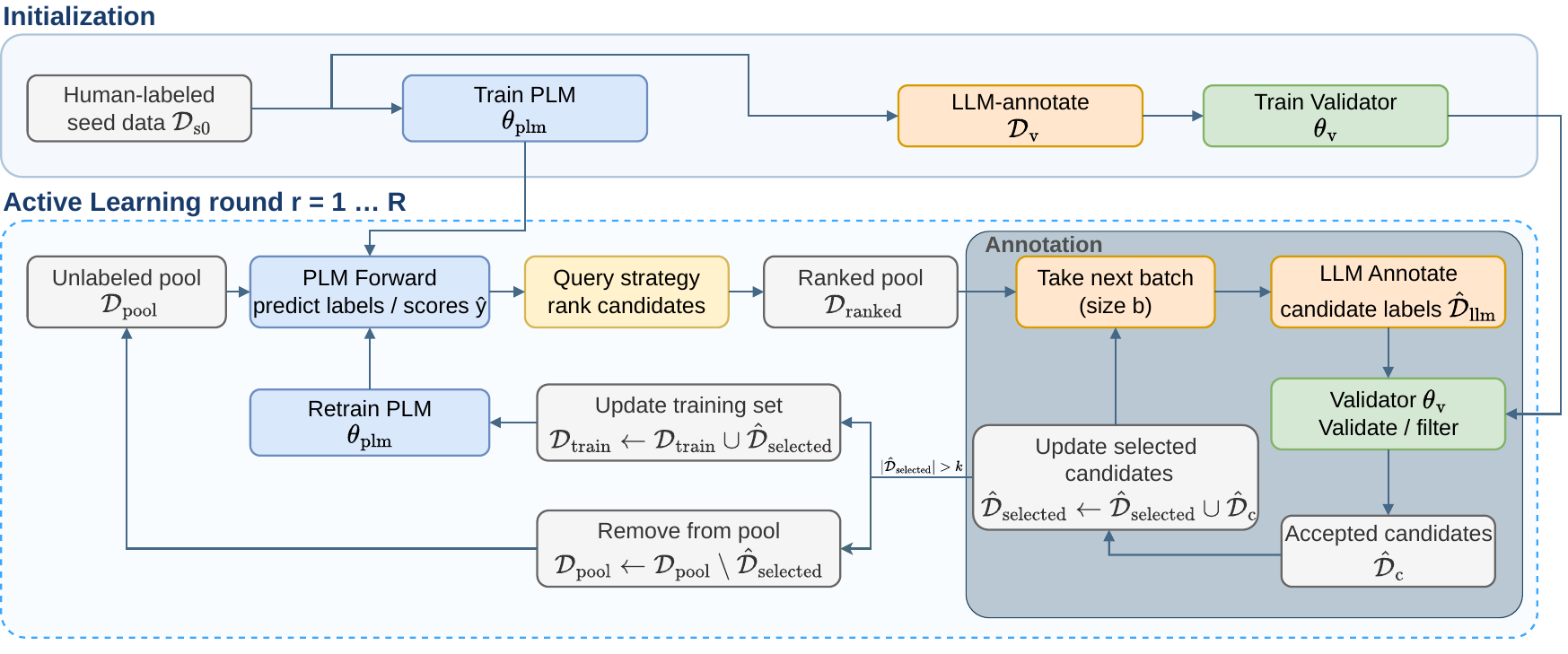}
    \caption{Detailed VALAA Active Learning process.}
    \label{fig:training_loop}
\end{figure}

%\begin{figure*}[t]

%    \includegraphics[width=\textwidth]{Figures/al_loop.pdf} 

%    \caption{Active Learning Training Loop}
%    \label{fig:Comparison_of_annotation_evaluation_methods}
%\end{figure*}

%In this section, we detail the functioning of our VALAA framework. We explain how we jointly model sentence-level context and span-label interaction in the \validator architecture. 

\subsection{Overall framework}\label{sec:valaa_al}

%Our training process consists of an initialisation phase where the PLM is first trained using a small human-labeled subset $\mathcal{D}_\mathrm{s0}$. The \validator is then initialised using encoder weights from the PLM and then trained using $\mathcal{D}_\mathrm{v}$, a dataset derived from $\mathcal{D}_\mathrm{s0}$. Then, at each round of the learning loop, we select samples for annotation using existing acquisition strategies ~\cite{10.5555/1619410.1619452, settles2009active} detailed in Appendix \ref{sec:query_strategies}, prompt the LLM to output annotations and self-assessed confidence scores as uncertainty metrics. The output is then evaluated using the \validator. Finally, reliable annotations are added to the training set.
%SONDES
VALAA augments a standard LLM-based AL pipeline with a learned \validator\ that filters LLM-generated annotations before they are incorporated into the training set. The complete process is illustrated in Figure~\ref{fig:training_loop}. The framework starts with a small human-labeled seed set $\mathcal{D}_\mathrm{s0}$. We first train the PLM on $\mathcal{D}_\mathrm{s0}$, then initialize the \validator\ from the PLM encoder weights and train it on $\mathcal{D}_\mathrm{v}$, a dataset built from $\mathcal{D}_\mathrm{s0}$ (see paragraph \validator dataset curation). At each AL round, a query strategy selects candidate samples from the unlabeled pool using a standard sampling method such as entropy sampling~\cite{10.5555/1619410.1619452,settles2009active}.
%(see Section~\ref{sec:query_strategies} for results with other strategies). 
The LLM generates annotations whose reliability is assessed by the \validator. Only those predicted to be reliable are added to the training set.

%In our VALAA framework, the \validator learns to recognize how a specific LLM produces unreliable annotations. Since the LLM itself does not change over rounds, we hypothesize that its systematic failure modes are stationary properties of the LLM, precluding domain drift and making a one-time initialization of the \validator sufficient. This hypothesis is supported by the empirical evidence in Section \ref{sec:al_performances} and Section \ref{sec:noise_accumulation}. The entire training process is described in Algorithm~\ref{alg:training_loop_algo}. 
%SONDES
More specifically, the \validator\ is designed to learn recurrent failure patterns in the outputs of a given LLM and to block unreliable annotations from entering the AL loop. Since the LLM remains unchanged throughout AL, we hypothesize that its dominant error modes are stable enough across rounds to make a one-time initialization of the \validator\ effective. We provide empirical evidence for this assumption in Sections~\ref{sec:noise_accumulation} and~\ref{sec:validator_performance}. 
%The complete process is given in Algorithm~\ref{alg:training_loop_algo}.

Let $S = (t_1, \dots, t_T)$ be a tokenized sentence.
A span is a pair $s = (i, j)$ with $1 \leq i \leq j \leq T$,
and an annotation is a tuple $(s, \ell)$ where $\ell \in
\mathcal{L}$ is the finite label set. We denote the ground-truth annotations by $\mathcal{G} =
\{(s_k, \ell_k)\}_{k=1}^{|\mathcal{G}|}$ and the LLM-generated annotations by
$\mathcal{A} = \{(\hat{s}_m, \hat{\ell}_m)\}_{m=1}^{|\mathcal{A}|}$. 
%Given two spans $s$ and $s'$, their intersection  is given by:

%\begin{equation}
%  \begin{split}
%    I(s, s') = \max\!\Big(0,\;&\min(j,j') \\
%                           &- \max(i,i') + 1\Big)
%  \end{split}
%  \label{eq:intersection}
%\end{equation}

%\input{algorithm}

\subsubsection{Pool initialization}

 Following previous works \cite{kholodna2024llms,zhang2023llmaaa}, we denote by $\mathcal{D}_\mathrm{s0}$ a small seed set of 100 randomly selected human-labeled examples. This set is used to train the initial PLM and construct the validator training dataset $\mathcal{D}_\mathrm{v}$. It also provides the examples used for in-context learning (ICL) by the LLM~\citep{brown2020language}. Depending on the dataset, $\mathcal{D}_\mathrm{s0}$ ranges from 0.2\% to 1\% of the training pool, as detailed in Table~\ref{tab:datasets}. The remaining examples form the unlabeled pool $\mathcal{D}\mathrm{pool}$.
 %, used to initialize the \validator and the PLM. The same seed set is used as in-context learning (ICL) examples to the LLM to enhance its performance \citep{brown2020language}. $\mathcal{D}_\mathrm{s0}$ is selected randomly and represents between 0.16\% and 1\% of the train data pool, as detailed in Table \ref{sec:dataset_metrics}. The remaining data constitute the unlabeled pool $\mathcal{D}_\mathrm{pool}$.

\subsubsection{\validator dataset curation}

We derive $\mathcal{D}_\mathrm{v}$ from  $\mathcal{D}_\mathrm{s0}$ to train the \validator. To do so, we prompt the LLM to annotate $\mathcal{D}_\mathrm{s0}$, then compare each predicted annotation $a = (\hat{s}, \hat{\ell})$ in $\mathcal{D}_\mathrm{v}$ with its ground-truth counterpart $g = (s, \ell)$ to derive a binary label. %Rather than relying on exact span matching, which would be overly strict given the variability in how LLMs delineate event boundaries, we compute a composite score combining a span score and a label score. 
%SONDES
We define annotation quality under an exact-match criterion: an annotation is
considered correct only when its span coincides exactly with the ground-truth span and its type matches the ground-truth label. Formally, given a predicted
annotation $(\hat{s}, \hat{\ell})$ with $\hat{s} = (\hat{\imath}, \hat{\jmath})$ and a ground-truth annotation $(s, \ell)$ with $s = (i, j)$, the binary training label is

\begin{equation}
    y = \mathbf{1}\big[\hat{\imath} = i \;\wedge\; \hat{\jmath} = j \;\wedge\; \hat{\ell} = \ell\big]
\end{equation}

\noindent so that $y = 1$ requires both exact localization and correct categorization of the mention, which are the two dimensions of annotation quality modeled by the \validator. This criterion aligns the supervision signal with the standard exact-match evaluation protocol used in sequence labeling. The resulting labels are
therefore stricter, but unambiguous, and the \validator{} learns to reject near-misses rather than treating them as acceptable.

%SONDES
We also assign a label when the LLM predicts no mentions ($\mathcal{A} = \emptyset$). In this case, the prediction asserts that the sentence contains no relevant mention, and its correctness is determined by whether the ground-truth annotation set is also empty:

%This criterion is extended to sentences that contain no annotation mention. When $\mathcal{A} = \emptyset$, the prediction is treated as the explicit assertion that the sentence contains no annotation, and the derived label is

\begin{equation}
    y = \mathbf{1}\big[\mathcal{G} = \emptyset\big]
\end{equation}

\noindent An empty prediction is correct ($y = 1$) if and only if the reference sentence contains no ground-truth mentions, and incorrect ($y = 0$) when the model has missed at least one ground-truth mention.

\subsection{Validator model}

The \validator assesses the reliability of LLM-generated annotations, including empty predictions when the LLM identifies no mentions. It jointly models \textbf{sentence-level context} and \textbf{span-label interaction}. 
Given a candidate LLM annotation, the \validator evaluates both the proposed span and its associated label. To do so, it uses a lightweight encoder such as DeBERTa \cite{hedeberta} applied to a structured input format tailored to the annotation in question. 
%A classification head composed of a fully connected layer then projects the encoder’s representation into a unique logit. A sigmoid function is then applied to have an initial estimate of annotation validity. This initial estimate can be further refined using confidence signals derived from the LLM’s own representation. 
%SONDES
%Two classification heads are applied on top of the encoder, one trained on annotated sentences and the other on unannotated ones. The encoder output is passed to the head matching the input type to produce an estimate validity.
Two classification heads are added on top of the encoder: one is trained on sentences for which the LLM predicts at least one mention, and the other on sentences for which it predicts none. The encoder output is routed to the corresponding head, which estimates the validity of the LLM prediction.
%We rely on the formalism introduced in Section \ref{sec:valaa_al}.
Throughout this section, we adopt the notation introduced in Section~\ref{sec:valaa_al}.

\begin{comment}
and introduce $\mathcal{V} = \{(\hat{s}_v, \hat{\ell}_m)\}_{m=1}^{A}$ the LLM annotations.
\end{comment}

\subsubsection{Input format}

 %Given a LLM annotation, the input  format  of  the  \validator is a concatenation of four parts:
 %SONDES
 For candidate sentences in which the LLM predicts no mentions, the input to the \validator consists only of the sentence. Otherwise, for each candidate annotation, the input to the \validator is built by concatenating three elements:

\begin{itemize}[noitemsep]
    \item Input sentence $S = (t_1, \dots, t_T)$;
    \item Special \texttt{[SEP]} token separating the sentence from the candidate label;
    \item The candidate label \texttt{[CAT]}.
\end{itemize}

%SONDES
%This format explicitly marks the span to be evaluated while preserving the full sentence context and exposing the candidate label to the encoder.

%\includegraphics[width=0.5\textwidth]{Figures/input_format.pdf} 

\begin{center}
\resizebox{0.48\textwidth}{!}{%
\begin{tikzpicture}[
  node distance = 0.15cm,          % uniform gap between boxes
  sqbox/.style={
    minimum width   = 1cm,
    minimum height  = 0.92cm,
    fill            = #1,
    draw            = none,
    rounded corners = 3pt,
    align           = center,
    inner sep       = 4pt,
    font            = \large\ttfamily\bfseries\boldmath,
    text            = colText
  }
]

\node[sqbox=colContext]                         (s1) {$[\ldots]$};
\node[sqbox=colContext, right=of s1]            (s2) {$t_{k-1}$};
\node[sqbox=colTarget, text=white, right=of s2] (s3) {$t_{k}$};
\node[sqbox=colTarget, text=white, right=of s3] (s4) {$[\ldots]$};
\node[sqbox=colTarget, text=white, right=of s4] (s5) {$t_{k+p}$};
\node[sqbox=colContext, right=of s5]            (s6) {$t_{k+p+1}$};
\node[sqbox=colContext, right=of s6]            (s7) {$[\ldots]$};
\node[sqbox=colSep, right=of s7]                (s8) {[SEP]};
\node[sqbox=colCat, text=white, right=of s8]    (s9) {[CAT]};

\end{tikzpicture}}
\end{center}

%For candidates sentences without an annotation, the input to the \validator is restricted to the sentence. 
%For candidate sentences in which the LLM predicts no mentions, the input to the \validator consists only of the sentence.

\subsubsection{Hidden representation}\label{sec:hidden_rep}

We construct a representation $\mathbf{h}$ that captures both the global sentence context and the local interaction between a candidate span and its associated label. Given a candidate annotation $a \in \mathcal{A} = \{(\hat{s}_m, \hat{\ell}_m)\}_{m=1}^{A}$, we first compute a span 
representation $\mathbf{h}_{\hat{s}_m}$ and a label representation $\mathbf{h}_{\hat{\ell}_m}$ by averaging the token embeddings associated with the span and the label, respectively:
%as the mean of their constituent token representation:

% Span average representation
\begin{align}
    \mathbf{h}_{\hat{s}_m} = \frac{1}{|\mathcal{T}_{\hat{s}_m}|} \sum_{j \in \mathcal{T}_{\hat{s}_m}} \mathbf{h}_j
&&
% Label average representation
    \mathbf{h}_{\hat{\ell}_m} = \frac{1}{|\mathcal{T}_{\hat{\ell}_m}|} \sum_{i \in \mathcal{T}_{\hat{\ell}_m}} \mathbf{h}_i
\end{align}

\noindent where $\mathcal{T}_{\hat{s}_m}$ and $\mathcal{T}_{\hat{\ell}_m}$ denote the sets of token 
indices corresponding respectively to the span $\hat{s}_m$ and the label $\hat{\ell}_m$. We define the final representation as:

% Final representation
\begin{equation}
    \mathbf{h} = \mathbf{h}_{\text{CLS}} \oplus [\mathbf{h}_{\hat{s}_m} \odot \mathbf{h}_{\hat{\ell}_m}]
\end{equation}

\noindent where $\odot$ denotes element-wise multiplication, capturing the interaction between a 
candidate span and its associated label, and $\oplus$ denotes concatenation, balancing sentence-level context represented by $\mathbf{h}_{\text{CLS}}$ with local span-label representations. 
For sentences such that $\mathcal{A} = \emptyset$, no span-label pair is available, and the interaction term $[\mathbf{h}_{\hat{s}_m} \odot \mathbf{h}_{\hat{\ell}_m}]$ is undefined. We rely solely on the sentence-level representation and set $\mathbf{h} = \mathbf{h}_{\text{CLS}}$.

The two cases yield representations of different dimensionality. We attach two  separate MLP heads to the shared encoder, $\mathrm{MLP}_{\text{ann}} : \mathbb{R}^{2d} 
\rightarrow \mathbb{R}$ and $\mathrm{MLP}_{\text{nil}} : \mathbb{R}^{d} \rightarrow \mathbb{R}$, where $d$ is the encoder hidden size. This approach resolves the dimensionality mismatch, allows each head to specialize in its own decision, and avoids the model becoming biased toward tasks that are more complex or have more training examples.

%Add arguments about dual head architecture : -> can become biased toward tasks that are more complex
%-> Dataset size difference can have an impact 

\subsubsection{Output format}

The \validator outputs a scalar score $\hat{y} = \sigma(\mathrm{MLP}_{\text{ann}}(\mathbf{h}))$ if $\mathcal{A} \neq \emptyset$ and $\hat{y} = \sigma(\mathrm{MLP}_{\text{nil}}(\mathbf{h}))$ otherwise, where $\sigma(z) = \frac{1}{1 + e^{-z}}$ is the sigmoid function. We train the encoder and both heads by minimizing the binary cross-entropy $\mathcal{L} = -\frac{1}{N} \sum_{i=1}^{N} \left[ y_i \log(\hat{y}_i) + (1 - y_i) \log(1 - \hat{y}_i) \right]$. Each head receives gradients only from its own candidates, while the shared encoder is updated by both. We select a separate classification threshold for each head by $k$-fold cross-validation on $\mathcal{D}_{\text{v}}$.

\begin{comment}
    \bottomrule
    \toprule

\rowcolor{gray!15}
\multicolumn{15}{c}{GPT-oss-20B} \\

\textsc{prompting} & 100 / 100  & $\text{52.1}$ & $\text{47.8}$ & $\text{55.4}$ & $\text{51.7}$ & $\text{47.7}$ & $\text{55.8}$ & $\text{72.3}$ & $\text{75.1}$ & $\text{73.7}$ & $\text{60.9}$ & $\text{62.3}$ & $\text{61.6}$ & 57.7\\

    %train on all the dataset generated by a LLM
\textsc{few-shot distil} & 100 / all & $\text{56.3}$ & $\text{50.9}$ & $\text{56.0}$ & $\text{55.8}$ & $\text{51.0}$ & $\text{58.3}$ & $\text{74.0}$ & $\text{73.7}$ & $\text{73.8}$ & $\text{63.7}$ & $\text{55.7}$ & $\text{59.5}$ & 58.8\\

\textsc{llm in the loop} & 100 / 500 & $\text{58.7}$ & $\text{51.6}$ & $\text{55.1}$ & $\text{61.3}$ & $\text{56.8}$ & $\text{62.5}$ & $\text{76.3}$ & $\text{76.4}$ & $\text{76.3}$ & $\text{68.2}$ & $\text{63.2}$ & $\text{65.6}$ & 62.6\\

\textsc{llmaaa} & 100 / 500  & $\text{55.9}$ & $\text{49.4}$ & $\text{53.4}$ & $\text{59.2}$ & $\text{54.3}$ & $\text{60.2}$ & $\text{78.0}$ & $\text{77.6}$ & $\text{77.8}$ & $\text{67.7}$ & $\text{63.5}$ & $\text{65.5}$ & 61.5\\

    \cmidrule(lr){1-15} % Separation line
    
VALAA & 100 / 500 & $\text{58.9}$ & $\textbf{52.8}$ & $\text{56.8}$ & $\textbf{66.8}$ & $\textbf{63.6}$ & $\textbf{67.6}$ & $\textbf{78.8}$ & $\textbf{80.4}$ & $\textbf{79.6}$ & $\textbf{68.7}$ & $\textbf{64.7}$ & $\textbf{66.6}$ & \textbf{65.7}\\

\end{comment}
%\section{Noise Accumulation}\label{sec:noise}
\section{Noise Characterization}\label{sec:noise}

Systematic errors in LLM-generated annotations often limit LLM-based AL performance. Previous work has analyzed annotation noise in broader settings~\cite{chinchor-sundheim-1993-muc,merdjanovska-etal-2024-noisebench}. Building on these efforts, we decompose LLM annotation errors for sequence labeling into four dimensions: \emph{semantic confusion}, \emph{boundary instability}, \emph{entity omission}, and \emph{spurious entity}. This decomposition provides a more fine-grained view of the error patterns that hinder the effectiveness of LLM-based AL. 

%a better, more systematic and comprehensive approach to understanding the factors that hinder the effectiveness of LLM-based AL. 
Using the notation introduced in Section~\ref{sec:valaa_al}, let $\mathcal{G}$ denote the set of ground-truth annotations and $\mathcal{A}$ the set of LLM predictions for a sentence. 
%
%Given two spans $s$ and $s'$, we measure their overlap using token-level Intersection over Union (IoU), defined as $\mathrm{IoU}(s, s') = I(s, s') / U(s, s')$, where $U(s, s') = |s| + |s'| - I(s, s')$ denotes the union span size. By definition, $\mathrm{IoU} = 1$ if and only if $s = s'$, $\mathrm{IoU} \in (0,1)$ for partial overlap, and $\mathrm{IoU} = 0$ for disjoint spans.
%
For each predicted annotation $(\hat{s}_m, \hat{\ell}_m) \in \mathcal{A}$, we define its best-matching ground-truth span as $g^*(\hat{s}_m) = \arg\max_{(s_k,\ell_k) \in \mathcal{G}} \mathrm{IoU}(\hat{s}_m, s_k)$ and denote by $i_m$ the corresponding IoU score, 
%where $\mathrm{IoU}(s, s')$ is the token-level Intersection over Union score between spans $s$ and $s'$. 
where IoU is the token-level Intersection over Union score between two spans.
This induces a partition of $\mathcal{A}$ into three disjoint subsets:
\begin{itemize}[noitemsep,topsep=0pt]
    \item 
the set of exact span matches
$\mathcal{A}_{\mathrm{exact}} = \bigl\{(\hat{s}_m, \hat{\ell}_m) \in \mathcal{A} : i_m = 1\bigr\}$;
    \item 
the set of partial span matches
$\mathcal{A}_{\mathrm{partial}} = \bigl\{(\hat{s}_m, \hat{\ell}_m) \in \mathcal{A} : 0 < i_m < 1\bigr\}$;
    \item 
the set of null span matches
$\mathcal{A}_{\mathrm{null}} = \bigl\{(\hat{s}_m, \hat{\ell}_m) \in \mathcal{A} : i_m = 0\bigr\}$.
\end{itemize}
The four considered noise characterization metrics are then defined as follows:

\begin{comment}
\begin{align}
  \mathcal{A}_{\mathrm{exact}}
    &= \bigl\{(\hat{s}_m, \hat{\ell}_m) \in \mathcal{A}
       : \iota_m = 1\bigr\},   \label{eq:exact}\\
  \mathcal{A}_{\mathrm{partial}}
    &= \bigl\{(\hat{s}_m, \hat{\ell}_m) \in \mathcal{A}
       : \iota_m \in (0, 1)\bigr\},  \label{eq:partial}\\
  \mathcal{A}_{\mathrm{null}}
    &= \bigl\{(\hat{s}_m, \hat{\ell}_m) \in \mathcal{A}
       : \iota_m = 0\bigr\}  \label{eq:null}
\end{align}
\end{comment}

\noindent\begin{longtable}{@{}p{0.75\textwidth}p{0.05\textwidth}p{0.2\textwidth}@{}}
  \multicolumn{3}{l}{\textbf{Semantic confusion}} \\ \hline
Semantic confusion occurs when the LLM identifies the correct span but assigns the wrong label. Formally, we define the set of semantic errors as
$\mathcal{E}_{\mathrm{sem}} = \bigl\{(\hat{s}_m, \hat{\ell}_m) \in 
\mathcal{A}_{\mathrm{exact}} \mid \hat{\ell}_m \neq \ell_{g^*(\hat{s}_m)}\bigr\}$. 
Normalizing by $|\mathcal{A}_{\mathrm{exact}}|$ yields a conditional measure of label quality given that the span was correctly localized.
&&
\begin{equation*}
  \rho_{\mathrm{sem}} = \frac{|\mathcal{E}_{\mathrm{sem}}|}{|\mathcal{A}_{\mathrm{exact}}|}
  \label{eq:rho_sem}
\end{equation*}
\\ \\
\multicolumn{3}{l}{\textbf{Boundary instability}} \\ \hline
Boundary instability occurs when the LLM identifies the text region  but predicts imprecise span boundaries. We define the set of such errors as
$\mathcal{E}_{\mathrm{bound}} = \mathcal{A}_{\mathrm{partial}}$ and measure their prevalence via the boundary instability rate.
&&
\begin{equation*}
  \rho_{\mathrm{bound}} = \frac{|\mathcal{E}_{\mathrm{bound}}|}{|\mathcal{A}|}
  \label{eq:rho_tok}
\end{equation*}
\\
\multicolumn{3}{l}{\textbf{Spurious entity}} \\ \hline
Spurious entities are predicted spans that do not overlap with any ground-truth annotation. We define the set of such errors as $\mathcal{E}_{\mathrm{hal}} = \mathcal{A}_{\mathrm{null}}$ and measure their frequency through the spurious entity rate.
&&
\begin{equation*}
  \rho_{\mathrm{hal}} = \frac{|\mathcal{E}_{\mathrm{hal}}|}{|\mathcal{A}|}
  \label{eq:rho_hal}
\end{equation*}
\\
\multicolumn{3}{l}{\textbf{Entity omission}} \\ \hline
Entity omission occurs when a ground-truth span does not overlap with any predicted span. Formally, we define the set of omitted entities as
$\mathcal{E}_{\mathrm{om}} = \bigl\{(s_k, \ell_k) \in \mathcal{G} \mid
\forall\,(\hat{s}_m, \hat{\ell}_m) \in \mathcal{A},\;
\mathrm{IoU}(s_k, \hat{s}_m) = 0\bigr\}$, and measure their prevalence through the omission rate.
The rates $\rho_{\mathrm{hal}}$ and $\rho_{\mathrm{bound}}$ are normalized by $|\mathcal{A}|$ (precision-side), while $\rho_{\mathrm{om}}$ is normalized by $|\mathcal{G}|$ (recall-side).

&&
\begin{equation*}
  \rho_{\mathrm{om}} = \frac{|\mathcal{E}_{\mathrm{om}}|}{|\mathcal{G}|}
  \label{eq:rho_om}
\end{equation*}
\end{longtable}
\addtocounter{table}{-1}

\section{Experiments}

\subsection{Baselines}

We compare VALAA against prior LLM-based AL approaches for sequence labeling,
%. Though the field of LLMs in active learning loop is still
%in its early stages we provide a meaningful comparison 
covering ICL, supervised learning, standard AL, and noisy supervised learning. We report results for the following methods: 
\begin{itemize}
    \item LLM baselines: \textbf{\textsc{prompting}} \cite{brown2020language}, which uses few-shot ICL with examples drawn from the human-labeled seed set $\mathcal{D}_\mathrm{s0}$. 
    \item Supervised baselines: \textbf{\textsc{supervised (gt)}}, where the PLM is trained only on the human-labeled seed set $\mathcal{D}_\mathrm{s0}$, and \textbf{\textsc{few-shot distil}}, where the PLM is trained on $\mathcal{D}_\mathrm{s0}$ together with LLM-generated annotations. 
    \item LLM-based AL baselines: \textbf{\textsc{llm in the loop}} \cite{kholodna2024llms}, which performs AL using the LLM as an annotator, and \textbf{\textsc{llmaaa}} \cite{zhang2023llmaaa}, which uses a learnable reweighting strategy to handle noisy annotations.
    %exploits an automatic reweighting technique to assign training samples with learnable weights.

\end{itemize}

\subsection{Datasets and metrics}\label{sec:dataset_metrics}

To assess both the effectiveness and robustness of our proposed approach, we conduct a large-scale evaluation on two popular sequence labeling tasks, NER and ED. For NER, we use CoNLL03  \cite{tjong-kim-sang-de-meulder-2003-introduction} and OntoNotes \cite{weischedel2009ontonotes}. For ED, we use ACE05 \cite{Doddington04ace} and the English part of MEE \cite{pouran-ben-veyseh-etal-2022-mee}, MEE$_{EN}$. 
%SONDES
These datasets, presented in more detail in Table~\ref{tab:datasets}, span different domains, label inventories, and levels of annotation difficulty, providing a broad test bed for evaluating LLM-based AL under realistic sequence-labeling conditions.

\addtolength{\tabcolsep}{3pt}
\begin{table*}[h]
\centering
\begin{tabular}{lccccccc}
\toprule
 & & \multicolumn{3}{c}{\textbf{Nb. samples}} \\ 
 \cmidrule{3-5}
 \textbf{Dataset} & \textbf{Task} & \textbf{Train} & \textbf{Dev} & \textbf{Test} & \textbf{Nb. Types} & \textbf{w/ annot} (\%) &  \textbf{$\mathcal{D}_\mathrm{s0}$} (\%) \\
\midrule
ACE05      & ED & 16531 & 1870 & 2519 & 33 & 19.2 & 0.6 \\
MEE$_{EN}$     & ED & 10400 & 1300 & 1300 & 16 & 84.8  & 1.0 \\
CoNLL03   & NER & 14041  & 3250     & 3453     & 4 & 79.3 & 0.7 \\
OntoNotes   & NER & 59924  & 8528     & 8262     & 18 &  55.2 & 0.2\\
\bottomrule
\end{tabular}
\caption{Dataset statistics: \textbf{ w/ annot} is the proportion of sentences with at least one annotation, \textbf{$\mathcal{D}_\mathrm{s0}$} is the relative proportion of the seed pool compared to the train set.}
%(train/dev/test sizes in number of instances, and number of event types). \textbf{\#ET} denotes the number of different entity type. \textbf{ w/ annotations} denotes the proportion of sentences with at least one annotation. \textbf{$\mathcal{D}_\mathrm{s0}$} indicates the relative  proportion of the seed pool compared to the train dataset.}
\label{tab:datasets}
\end{table*}
\addtolength{\tabcolsep}{-3pt}

For evaluation, we report span-level F1 for both ED and NER. F1 is computed under an exact-match criterion: a prediction is counted as correct only if both its span and its label exactly match a ground-truth annotation. For ED, this metric corresponds to the Trigger Classification (TC) score sometimes used in prior work \citep{ahn-2006-stages}.

%both using an exact-match policy (only counted as correct when both the span and the label match the ground truth).

%\subsection{Metrics}

%For ED, following \cite{ahn-2006-stages}, we report the F1 scores for Trigger Identification (TI), which measures the correct identification of triggers, Event Identification (EI), which measures the correct classification of event types, and Trigger Classification (TC), which corresponds to the correct identification of the trigger-event pair (event mention). For NER, we adopt the standard evaluation methodology, reporting Precision (P), Recall (R), and F1-score based on exact matches between predicted and ground-truth entities.
%SONDES
%For ED, following \citet{ahn-2006-stages}, we report three evaluation metrics: Trigger Identification (TI), which measures whether the trigger span is correctly identified; Trigger Classification (TC), which requires both correct trigger localization and correct event type assignment; Event Identification (EI), which evaluates correct event-type prediction. 
%For NER, we follow the exact-match evaluation protocol and report Precision (P), Recall (R), and F1. An entity is counted as correct only when both its span and label exactly match the ground truth.

\subsection{Implementation details}\label{sec:implementation_details}

We perform AL for 10 rounds, selecting 50 data samples per round. 
%We use the small subset of 100 examples $\mathcal{D}_\mathrm{s0}$ for initialization and 400 LLM-annotated data samples from $\mathcal{D}_{\text{pool}}$.
%SONDES 
The initial seed set $\mathcal{D}_{\mathrm{s0}}$ contains 100 human-labeled examples that are used for the first two initialization rounds. Then, 400 additional LLM-annotated data samples drawn from $\mathcal{D}_{\mathrm{pool}}$ are used during the eight remaining rounds. To ensure robustness, each experiment is repeated five times.
We use the PyTorch \cite{paszke2019pytorch} implementation of DeBERTa  as the backbone for the \validator and the PLM in all methods. At the beginning of each AL run, $\mathcal{D}_{\mathrm{s0}}$ is randomly sampled from the training set, and the remaining training examples form $\mathcal{D}_{\mathrm{pool}}$. For ED, we follow the splits introduced by \citet{huang2024textee} to ensure reproducibility.
The reported results use entropy sampling to select samples for annotation, but we obtained similar results with other methods (such as least-confidence).
%in all baselines and apply random initialization at the beginning of the AL loop. To ensure robustness of our results, we run each experiment 5 times. We randomly sample $\mathcal{D}_\mathrm{s0}$ from the train set and use the rest of the train set as $\mathcal{D}_{\text{pool}}$. For ED, we keep the same methodology and use the different splits introduced by \cite{huang2024textee} to ensure reproducibility.  
%For annotation, we consider three open-weight LLMs. We chose both non-reasoning models, Gemma3-12B \cite{gemma3technicalreport}, and reasoning models, Qwen3-14B \cite{yang2025qwen3technicalreport} and GPT-oss-20B \cite{openai2025gptoss120bgptoss20bmodel}. 
%SONDES
For annotation, we consider three open-weight LLMs:  Gemma4-4B~\cite{gemmateam2026gemma4technicalreport} and Qwen3.5-9B \cite{qwenteam2026qwen35omnitechnicalreport}, as small LLMs, and Qwen3.5-27B~\cite{qwenteam2026qwen35omnitechnicalreport}, as representative of larger and more capable LLMs. 
All experiments are conducted on a single NVIDIA A100 40GB GPU. Models are trained for up to 100 epochs using the AdamW optimizer \cite{loshchilov2019} with a learning rate of 2e-5 and a batch size of 16. To reduce overfitting and improve training efficiency, we apply early stopping with a patience of 5 epochs \cite{du2019gradient}, based on the validation loss on $\mathcal{D}_\mathrm{s0}$. Additional reproducibility elements are provided with the code.

\section{Results}

%To assess the effectiveness of our framework, we show that it outperforms its counterparts with a significant gap. More interestingly, that gain in performance translates into a lower noise accumulation over rounds. We report mean and std values in Appendix \ref{sec:result_table_with_std}.

\subsection{Active learning performance}
\label{sec:al_performances}

Table~\ref{tab:result_table} and Figure~\ref{fig:performance_over_round} summarize the results across datasets and LLMs. As shown in Table~\ref{tab:result_table}, VALAA achieves strong overall performance, consistently outperforming \textsc{prompting} and \textsc{few-shot distil} for Qwen3.5-9B and Gemma4-4B, demonstrating clear improvements over simple baselines. VALAA also compares favorably with other AL frameworks, offering an average improvement of 2.1 F1 points and confirming the advantage of our dual sampling strategy. Figure~\ref{fig:performance_over_round} further shows that VALAA maintains a more stable performance over AL rounds. By filtering out  unreliable annotations, the \validator\ helps maintain a cleaner training set, resulting in more stable and sustained gains across successive rounds. This effect is particularly pronounced on the MEE$_{EN}$ dataset, which contains four times more annotations than ACE05: while competing approaches suffer from significant performance degradation across rounds, a symptom of label noise accumulation, VALAA continues to improve. We attribute this robustness to its superior ability to limit noise accumulation through its validation mechanism, making it especially well-suited to large and noisy annotation settings and more efficient than methods such as \textsc{llmaaa} that only  mitigate noise through reweighting strategies. These results show
%, along with complementary experiments for GPT-oss-20B in Appendix \ref{sec:result_table_with_std}, 
that VALAA delivers consistent improvements that are not tailored to any specific LLM.

%\subsection{Impact of Larger Models}
%\label{sec:impact_of_larger_models}

When we evaluate our approach with a larger model, using one recent competitive open-weight LLM, Qwen3.5-27B, we see that \textsc{VALAA} still outperforms \textsc{llm in the loop} and \textsc{llmaaa} by an average of 2 points, which demonstrates that our approach remains relevant with larger LLMs, which produce less noisy annotations. We also note that, for this larger model, the \textsc{few-shot distil} baseline is stronger than the AL approaches for OntoNotes.

\begin{table*}[t]
    \centering

    \resizebox{\textwidth}{!}{
    \begin{tabular}{llcccccccc}
    \toprule

    %level 1
    & & & \multicolumn{2}{c}{\textbf{ED}} & \multicolumn{2}{c}{\textbf{NER}} \\
    \cmidrule(lr){4-5} \cmidrule(lr){6-7}  % Separation line

    %level 2
    \textbf{Model} & 
    \textbf{Method} & 
    \textbf{$|\mathcal{D}_\mathrm{s0}| / |\mathcal{D}_\mathrm{total}|$} &
    \textbf{MEE$_{EN}$} & 
    \textbf{ACE05} &
    \textbf{CoNLL03} & 
    \textbf{OntoNotes} & 
    \textbf{Avg.}
    \\
    & &  & F1 & F1 & F1 & F1 &  \\
    \cmidrule(lr){2-8} % Separation line

%\rowcolor{gray!15}
& \textsc{supervised (gt)} & 100 / 100  & 60.0 & 32.5 & 77.9 & 57.3 & 56.9\\
\midrule

\multirow{5}{*}{Qwen3.5-9B} 
& \textsc{prompting} & 100 / 100 & 48.4 & 42.2 & 70.1 & 50.7 & 52.9\\
& \textsc{few-shot distil} & 100 / 500   & 54.7 & 43.5 & 76.5 & 57.3 & 58.0\\
& \textsc{llm in the loop} & 100 / 500  & 56.9 & 46.0 & 74.7 & 60.6 & 59.6\\
& \textsc{llmaaa} & 100 / 500  & \underline{57.0} & \underline{47.5} & \underline{77.0} & \underline{62.6} & \underline{61.0}\\
& \textbf{VALAA (ours)} & 100 / 500 & \textbf{60.8} & \textbf{48.7} & \textbf{79.6} & \textbf{63.0} & \textbf{63.0}\\
\midrule

\multirow{5}{*}{Gemma4-4B} 
& \textsc{prompting} & 100 / 100  & 49.7 & 40.9 & 69.3 & 48.8 & 52.2\\
& \textsc{few-shot distil} & 100 / 500 & 56.0 & 40.7 & 73.8 & 57.1 & 56.9\\
& \textsc{llm in the loop} & 100 / 500  & 56.0 & 48.7 & 74.2 & \underline{61.3} & 60.1\\
& \textsc{llmaaa} & 100 / 500  & \underline{57.3} & 48.1 & \underline{78.0} & \underline{59.9} & \underline{60.8}\\
& \textbf{VALAA (ours)} & 100 / 500   & \textbf{59.1} & \textbf{49.0} & \textbf{78.2} & \textbf{61.6} & \textbf{62.0}\\ 
\midrule

\multirow{5}{*}{Qwen3.5-27B} 
& \textsc{prompting} & 100 / 100  & 53.9 & 53.5 & \underline{81.3} & 64.2 & 63.2\\
& \textsc{few-shot distil} & 100 / 500 & 58.2 & 50.0 & 81.0 & \textbf{66.6} & 64.0\\
& \textsc{llm in the loop} & 100 / 500  & 58.4 & \underline{54.7} & 79.2 & 65.1 & 64.4\\
& \textsc{llmaaa} & 100 / 500   & \underline{59.6} & \underline{54.7} & 81.2 & 64.8 & \underline{65.1}\\
& \textbf{VALAA (ours)} & 100 / 500  & \textbf{64.7} & \textbf{54.8} & \textbf{81.5} & \underline{65.9} &  \textbf{66.7}\\
%\midrule

%\multirow{5}{*}{Gemma4-31B}
%& \textsc{prompting} & 100 / 100  & 62.8 & \textbf{58.6} & \textbf{84.9} & \textbf{71.0} & \underline{69.3}\\
%& \textsc{few-shot distil} & 100 / 500 & 64.4 & 50.9 & \textbf{84.9} & \underline{70.2} & 67.6\\
%& \textsc{llm in the loop} & 100 / 500 & 64.8 & 55.9 & 80.5 & 69.8 & 67.8\\
%& \textsc{llmaaa} & 100 / 500  & \underline{65.7} & 56.6 & 79.7 & 66.7 & 67.2\\
%& \textbf{VALAA (ours)} & 100 / 500  & \textbf{66.6} & \underline{58.5} & \underline{82.3} & \textbf{71.0} & \textbf{69.6}\\
    \bottomrule
    \end{tabular}}
    \caption{Main results for VALAA and baseline methods across four datasets and three LLMs. We report the average performance over five runs. The best results are shown in \textbf{bold} and the second-best results are \underline{underlined} %(XX) = number of distinct classes.
    }
    \label{tab:result_table}
\end{table*}

%%%%%
%%%%% Fig with 2x2 plots
%%%%%
\begin{figure*}[h]
    \centering
    \makebox[\linewidth][c]{%   % <-- wraps the whole tikzpicture
\begin{tikzpicture}
%\begin{groupplot}[
%  group style={
%    group size=2 by 2,
%    horizontal sep=1.2cm,
%    vertical sep=1.2cm
%  },
%]
\begin{groupplot}[
  group style={
    group size=4 by 1,
    horizontal sep=0.6cm,
    vertical sep=1.2cm,
  },
  legend to name=sharedlegend,
  legend columns=3,
  width=4.1cm,                  % <-- compact subplots
  height=3.8cm,
  tick label style={font=\scriptsize},
xtick style={draw=black, line width=0.4pt},
ytick style={draw=black, line width=0.4pt},
major tick length=2pt,
ytick align=center,
xtick align=center,
 yticklabel shift=-1.0pt,
]

% ================= BOTTOM RIGHT 11 =================
\nextgroupplot[
  title={MEE$_{EN}$},
  title style={yshift=-5pt},
  xmin=1, xmax=10,
  ymin=45, ymax=63,
  ylabel={F1},
  xlabel={Round},
]

\meanband{rred}{(1,48.6)(2,62.2)(3,62.4)(4,62.1)(5,62.0)(6,61.5)(7,61.1)(8,61.5)(9,61.5)(10,60.8)}{(1,53.2)(2,63.9)(3,63.7)(4,63.1)(5,63.5)(6,62.3)(7,62.4)(8,62.6)(9,62.2)(10,61.5)}{(1,44.0)(2,60.5)(3,61.1)(4,61.1)(5,60.5)(6,60.7)(7,59.8)(8,60.4)(9,60.8)(10,60.1)}

\meanband{ppurple}{(1,47.5)(2,61.8)(3,62.2)(4,60.5)(5,58.9)(6,58.1)(7,57.3)(8,56.4)(9,56.5)(10,56.9)}{(1,49.9)(2,63.8)(3,64.0)(4,61.0)(5,59.5)(6,59.3)(7,58.5)(8,57.5)(9,57.7)(10,59.2)}{(1,45.1)(2,59.8)(3,60.4)(4,60.0)(5,58.3)(6,56.9)(7,56.1)(8,55.3)(9,55.3)(10,54.6)}

\meanband{ggreen}{(1,47.4)(2,61.5)(3,61.2)(4,60.9)(5,59.2)(6,59.0)(7,58.1)(8,57.4)(9,57.1)(10,57.0)}{(1,50.4)(2,63.3)(3,63.0)(4,61.5)(5,59.8)(6,60.0)(7,59.7)(8,59.3)(9,57.8)(10,58.2)}{(1,44.4)(2,59.7)(3,59.4)(4,60.3)(5,58.6)(6,58.0)(7,56.5)(8,55.5)(9,56.4)(10,55.8)}

% Mark selected points (rred)
\addplot[
  only marks,
  mark=*,
  mark size=1pt,
  color=rred
] coordinates {(1,48.6)(2,62.2)(3,62.4)(4,62.1)(5,62.0)(6,61.5)(7,61.1)(8,61.5)(9,61.5)(10,60.8)};

% Mark selected points (ppurple)
\addplot[
  only marks,
  mark=triangle*,
  mark size=1pt,
  color=ppurple
] coordinates {(1,47.5)(2,61.8)(3,62.2)(4,60.5)(5,58.9)(6,58.1)(7,57.3)(8,56.4)(9,56.5)(10,56.9)};

% Mark selected points (ggreen)
\addplot[
  only marks,
  mark=diamond*,
  mark size=1pt,
  color=ggreen
] coordinates {(1,47.4)(2,61.5)(3,61.2)(4,60.9)(5,59.2)(6,59.0)(7,58.1)(8,57.4)(9,57.1)(10,57.0)};

% ================= BOTTOM LEFT 12 =================
\nextgroupplot[
  title={ACE05},
  title style={yshift=-5pt},
  xmin=1, xmax=10,
  ymin=5, ymax=56,
  xlabel={Round},
]

\meanband{rred}{(1,7.8)(2,29.1)(3,33.0)(4,37.9)(5,41.8)(6,44.6)(7,47.6)(8,46.8)(9,47.1)(10,48.7)}{(1,12.2)(2,32.4)(3,37.4)(4,40.1)(5,47.6)(6,48.8)(7,53.4)(8,50.5)(9,50.6)(10,51.7)}{(1,3.4)(2,25.8)(3,28.6)(4,35.7)(5,36.0)(6,40.4)(7,41.8)(8,43.1)(9,43.6)(10,45.7)}

\meanband{ppurple}{(1,7.8)(2,30.4)(3,34.6)(4,42.3)(5,44.5)(6,44.8)(7,47.1)(8,46.3)(9,46.9)(10,46.0)}{(1,14.0)(2,34.9)(3,38.9)(4,45.5)(5,47.5)(6,47.8)(7,50.2)(8,49.0)(9,50.5)(10,49.9)}{(1,1.6)(2,25.9)(3,30.3)(4,39.1)(5,41.5)(6,41.8)(7,44.0)(8,43.6)(9,43.3)(10,42.1)}

\meanband{ggreen}{(1,7.5)(2,28.9)(3,31.5)(4,37.2)(5,42.8)(6,42.0)(7,45.4)(8,45.6)(9,47.5)(10,47.5)}{(1,13.1)(2,34.0)(3,34.9)(4,39.3)(5,46.1)(6,44.6)(7,48.4)(8,48.9)(9,49.2)(10,49.1)}{(1,1.9)(2,23.8)(3,28.1)(4,35.1)(5,39.5)(6,39.4)(7,42.4)(8,42.3)(9,45.8)(10,45.9)}

% Mark selected points (rred)
\addplot[
  only marks,
  mark=*,
  mark size=1pt,
  color=rred
] coordinates {(1,7.8)(2,29.1)(3,33.0)(4,37.9)(5,41.8)(6,44.6)(7,47.6)(8,46.8)(9,47.1)(10,48.7)};

% Mark selected points (ppurple)
\addplot[
  only marks,
  mark=triangle*,
  mark size=1pt,
  color=ppurple
] coordinates {(1,7.8)(2,30.4)(3,34.6)(4,42.3)(5,44.5)(6,44.8)(7,47.1)(8,46.3)(9,46.9)(10,46.0)};

% Mark selected points (ggreen)
\addplot[
  only marks,
  mark=diamond*,
  mark size=1pt,
  color=ggreen
] coordinates{(1,7.5)(2,28.9)(3,31.5)(4,37.2)(5,42.8)(6,42.0)(7,45.4)(8,45.6)(9,47.5)(10,47.5)};

% ================= BOTTOM RIGHT 21 =================
\nextgroupplot[
  title={CoNLL03},
  title style={yshift=-5pt},
  xmin=1, xmax=10,
  ymin=60, ymax=80,
    xlabel={Round},
]

\meanband{rred}{(1,63.0)(2,78.0)(3,78.6)(4,78.0)(5,77.8)(6,77.7)(7,78.7)(8,78.7)(9,78.7)(10,79.6)}{(1,67.8)(2,79.8)(3,80.6)(4,79.7)(5,79.9)(6,78.8)(7,80.5)(8,80.6)(9,81.2)(10,81.4)}{(1,58.2)(2,76.2)(3,76.6)(4,76.3)(5,75.7)(6,76.6)(7,76.9)(8,76.8)(9,76.2)(10,77.8)}

\meanband{ppurple}{(1,63.4)(2,78.4)(3,76.9)(4,75.8)(5,75.3)(6,75.2)(7,74.7)(8,76.2)(9,75.4)(10,74.7)}{(1,69.3)(2,79.8)(3,78.6)(4,77.1)(5,77.3)(6,77.3)(7,76.4)(8,77.6)(9,76.6)(10,77.1)}{(1,57.5)(2,77.0)(3,75.2)(4,74.5)(5,73.3)(6,73.1)(7,73.0)(8,74.8)(9,74.2)(10,72.3)}

\meanband{ggreen}{(1,65.6)(2,77.7)(3,78.3)(4,76.5)(5,76.0)(6,76.6)(7,76.6)(8,74.9)(9,77.4)(10,77.0)}{(1,69.2)(2,79.0)(3,80.0)(4,80.1)(5,78.8)(6,77.8)(7,77.1)(8,77.0)(9,79.2)(10,78.6)}{(1,62.0)(2,76.4)(3,76.6)(4,72.9)(5,73.2)(6,75.4)(7,76.1)(8,72.8)(9,75.6)(10,75.4)}

% Mark selected points (rred)
\addplot[
  only marks,
  mark=*,
  mark size=1pt,
  color=rred
] coordinates {(1,63.0)(2,78.0)(3,78.6)(4,78.0)(5,77.8)(6,77.7)(7,78.7)(8,78.7)(9,78.7)(10,79.6)};

% Mark selected points (ppurple)
\addplot[
  only marks,
  mark=triangle*,
  mark size=1pt,
  color=ppurple
] coordinates {(1,63.4)(2,78.4)(3,76.9)(4,75.8)(5,75.3)(6,75.2)(7,74.7)(8,76.2)(9,75.4)(10,74.7)};

% Mark selected points (ggreen)
\addplot[
  only marks,
  mark=diamond*,
  mark size=1pt,
  color=ggreen
] coordinates {(1,65.6)(2,77.7)(3,78.3)(4,76.5)(5,76.0)(6,76.6)(7,76.6)(8,74.9)(9,77.4)(10,77.0)};

% ================= BOTTOM RIGHT 22  =================
\nextgroupplot[
  title={OntoNotes},
  title style={yshift=-5pt},
  xmin=1, xmax=10,
  ymin=37, ymax=68,
    xlabel={Round},
]

\meanband{rred}{(1,41.6)(2,59.6)(3,60.0)(4,60.8)(5,63.1)(6,63.6)(7,64.2)(8,63.8)(9,63.2)(10,63.0)}{(1,48.8)(2,61.1)(3,61.8)(4,62.2)(5,65.1)(6,65.5)(7,66.0)(8,66.8)(9,65.5)(10,65.0)}{(1,34.4)(2,58.1)(3,58.2)(4,59.4)(5,61.1)(6,61.7)(7,62.4)(8,60.8)(9,60.9)(10,61.0)}

\meanband{ppurple}{(1,40.3)(2,57.9)(3,58.0)(4,58.5)(5,59.1)(6,58.7)(7,59.6)(8,59.1)(9,59.4)(10,60.6)}{(1,46.7)(2,60.2)(3,60.0)(4,60.6)(5,61.2)(6,61.0)(7,61.8)(8,61.2)(9,60.5)(10,63.1)}{(1,33.9)(2,55.6)(3,56.0)(4,56.4)(5,57.0)(6,56.4)(7,57.4)(8,57.0)(9,58.3)(10,58.1)}

\meanband{ggreen}{(1,40.5)(2,57.8)(3,58.1)(4,58.4)(5,59.5)(6,60.1)(7,60.3)(8,60.6)(9,60.7)(10,62.6)}{(1,45.6)(2,59.9)(3,60.2)(4,59.9)(5,61.4)(6,61.7)(7,61.4)(8,62.6)(9,62.9)(10,64.1)}{(1,35.4)(2,55.7)(3,56.0)(4,56.9)(5,57.6)(6,58.5)(7,59.2)(8,58.6)(9,58.5)(10,61.1)}

% Mark selected points (rred)
\addplot[
  only marks,
  mark=*,
  mark size=1pt,
  color=rred
] coordinates{(1,41.6)(2,59.6)(3,60.0)(4,60.8)(5,63.1)(6,63.6)(7,64.2)(8,63.8)(9,63.2)(10,63.0)};

% Mark selected points (ppurple)
\addplot[
  only marks,
  mark=triangle*,
  mark size=1pt,
  color=ppurple
] coordinates {(1,40.3)(2,57.9)(3,58.0)(4,58.5)(5,59.1)(6,58.7)(7,59.6)(8,59.1)(9,59.4)(10,60.6)};

% Mark selected points (ggreen)
\addplot[
  only marks,
  mark=diamond*,
  mark size=1pt,
  color=ggreen
] coordinates {(1,40.5)(2,57.8)(3,58.1)(4,58.4)(5,59.5)(6,60.1)(7,60.3)(8,60.6)(9,60.7)(10,62.6)};

\end{groupplot}

% ---- Top banner (spans the two top plots) ----
%% \fill[gray!10, draw=gray!40, rounded corners=2pt, line width=0.4pt]
%%   ([xshift=-2pt, yshift=22pt]group c1r1.north west) rectangle
%%   ([xshift= 2pt, yshift=36pt]group c2r1.north east);
%% \node[font=\small, text=black]
%%   at ($ ([yshift=29pt]group c1r1.north west)!0.5!
%%          ([yshift=29pt]group c2r1.north east) $) {Qwen3.5-9B};;

% ---- Define legend manually ----
\begin{scope}
\path (0,0) node {
\begin{tikzpicture}
\begin{axis}[
  hide axis,
  xmin=0, xmax=1,
  ymin=0, ymax=1,
  legend to name=sharedlegend,
  legend columns=-1,
  legend style={
    draw=gray!40,
    fill=gray!5,
    rounded corners=2pt,
    inner sep=3pt,
    font=\small,
    /tikz/every even column/.append style={column sep=0.8cm}
  }
]
\addlegendimage{rred,  mark=*,  mark size=1.5pt}
\addlegendentry{VALAA}

\addlegendimage{ggreen, mark=diamond*,  mark size=1.8pt}
\addlegendentry{\textsc{llmaaa}}

\addlegendimage{ppurple, mark=triangle*,  mark size=1.8pt}
\addlegendentry{\textsc{llm in the loop}}
\end{axis}
\end{tikzpicture}
};
\end{scope}

% Shared legend centered below the whole figure
\node[anchor=north] at ($(group c1r1.south west)!0.5!(group c4r1.south east)+(0,-1.0cm)$)
    {\pgfplotslegendfromname{sharedlegend}};

\end{tikzpicture}}
    \caption{Performance over AL rounds for VALAA and competing baselines across datasets for Qwen3.5-9B model.}
    \label{fig:performance_over_round}
\end{figure*}
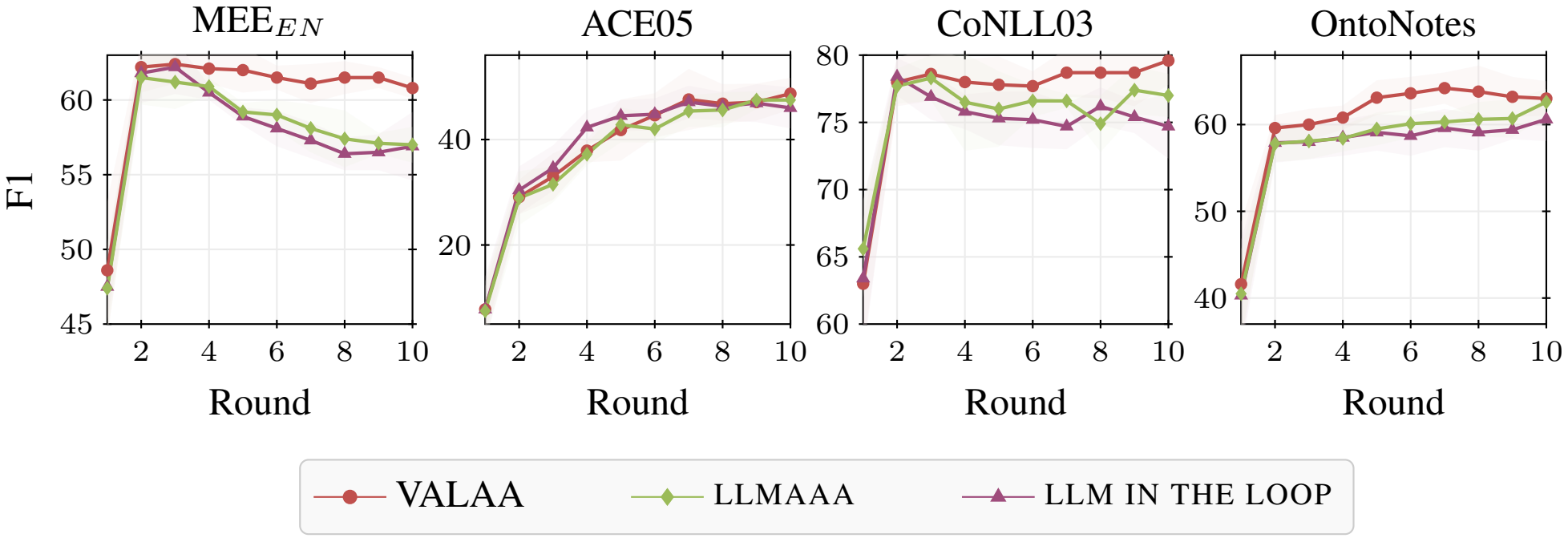

%%%%%
%%%%% Fig with 2x2 plots
%%%%%
\begin{figure*}
    \centering

\resizebox{\textwidth}{!}{
\begin{tikzpicture}

\begin{groupplot}[
  group style={
    group size=2 by 2,
    horizontal sep=0.7cm,
    vertical sep=1.2cm,
  },
  xtick={3,...,10},
  legend to name=sharedlegend,
  legend columns=3,
    tick label style={font=\scriptsize},
  xtick style={draw=ppurple, line width=0.4pt},
ytick style={draw=ppurple, line width=0.4pt},
major tick length=2pt,
ytick align=center,
xtick align=center,
 yticklabel shift=-1.0pt,
]

% ================= TOP LEFT 11 =================
\nextgroupplot[
  title={Semantic Confusion ($\rho_{\mathrm{sem}}$)},
  xmin=3, xmax=10,
  ymin=0, ymax=28,
  ylabel={Noise level},
]

%% Conll2003

\meanband{bblue}{(3,5.9)(4,11.2)(5,15.5)(6,15.8)(7,15.4)(8,15.3)(9,14.9)(10,14.5)}{
  (3,0)(4,0)(5,0)(6,0)(7,0)(8,0)(9,0)(10,0)
}{
  (3,0)(4,0)(5,0)(6,0)(7,0)(8,0)(9,0)(10,0)
}
\meanband[dashed]{bblue}{(3,6.8)(4,12.6)(5,16.5)(6,19.1)(7,20.1)(8,20.3)(9,21.5)(10,22.4)}{
  (3,0)(4,0)(5,0)(6,0)(7,0)(8,0)(9,0)(10,0)
}{
  (3,0)(4,0)(5,0)(6,0)(7,0)(8,0)(9,0)(10,0)
}

% Mark selected points (bblue)
\addplot[
  only marks,
  mark=*,
  mark size=1pt,
  color=bblue
] coordinates {
(3,5.9)(4,11.2)(5,15.5)(6,15.8)(7,15.4)(8,15.3)(9,14.9)(10,14.5) (3,6.8)(4,12.6)(5,16.5)(6,19.1)(7,20.1)(8,20.3)(9,21.5)(10,22.4)
};

%% ontoNotes

\meanband{ggreen}{(3,0.1)(4,2.1)(5,7.3)(6,10.1)(7,12.9)(8,14.0)(9,14.0)(10,14.7)}{
  (3,0)(4,0)(5,0)(6,0)(7,0)(8,0)(9,0)(10,0)
}{
  (3,0)(4,0)(5,0)(6,0)(7,0)(8,0)(9,0)(10,0)
}
\meanband[dashed]{ggreen}{(3,1.6)(4,7.1)(5,11.9)(6,16.2)(7,17.7)(8,20.1)(9,24.2)(10,27.9)}{
  (3,0)(4,0)(5,0)(6,0)(7,0)(8,0)(9,0)(10,0)
}{
  (3,0)(4,0)(5,0)(6,0)(7,0)(8,0)(9,0)(10,0)
}

% Mark selected points (ppurple)
\addplot[
  only marks,
  mark=square*,
  mark size=1pt,
  color=ggreen
] coordinates {
(3,0.1)(4,2.1)(5,7.3)(6,10.1)(7,12.9)(8,14.0)(9,14.0)(10,14.7)
(3,1.6)(4,7.1)(5,11.9)(6,16.2)(7,17.7)(8,20.1)(9,24.2)(10,27.9)
};

%% ace05

\meanband{rred}{(3,0.0)(4,4.4)(5,4.7)(6,5.0)(7,5.5)(8,5.5)(9,6.2)(10,6.1)}{
  (3,0)(4,0)(5,0)(6,0)(7,0)(8,0)(9,0)(10,0)
}{
  (3,0)(4,0)(5,0)(6,0)(7,0)(8,0)(9,0)(10,0)
}
\meanband[dashed]{rred}{(3,0.0)(4,5.4)(5,6.6)(6,7.7)(7,8.4)(8,9.8)(9,9.8)(10,11.0)}{
  (3,0)(4,0)(5,0)(6,0)(7,0)(8,0)(9,0)(10,0)
}{
  (3,0)(4,0)(5,0)(6,0)(7,0)(8,0)(9,0)(10,0)
}

% Mark selected points (rred)
\addplot[
  only marks,
  mark=triangle*,
  mark size=1pt,
  color=rred
] coordinates {
(3,0.0)(4,4.4)(5,4.7)(6,5.0)(7,5.5)(8,5.5)(9,6.2)(10,6.1)
(3,0.0)(4,5.4)(5,6.6)(6,7.7)(7,8.4)(8,9.8)(9,9.8)(10,11.0)
};

%% mee-en

\meanband{ppurple}{(3,2.9)(4,4.0)(5,4.4)(6,4.6)(7,4.7)(8,4.3)(9,4.3)(10,4.6)}{
  (3,0)(4,0)(5,0)(6,0)(7,0)(8,0)(9,0)(10,0)
}{
  (3,0)(4,0)(5,0)(6,0)(7,0)(8,0)(9,0)(10,0)
}
\meanband[dashed]{ppurple}{(3,5.7)(4,8.1)(5,8.3)(6,9.0)(7,9.6)(8,9.7)(9,10.6)(10,10.9)}{
  (3,0)(4,0)(5,0)(6,0)(7,0)(8,0)(9,0)(10,0)
}{
  (3,0)(4,0)(5,0)(6,0)(7,0)(8,0)(9,0)(10,0)
}

% Mark selected points (ppurple)
\addplot[
  only marks,
  mark=diamond*,
  mark size=1pt,
  color=ppurple
] coordinates {
(3,2.9)(4,4.0)(5,4.4)(6,4.6)(7,4.7)(8,4.3)(9,4.3)(10,4.6)
(3,5.7)(4,8.1)(5,8.3)(6,9.0)(7,9.6)(8,9.7)(9,10.6)(10,10.9)
};

% ================= TOP RIGHT =================
\nextgroupplot[
  title={Boundary Instability ($\rho_{\mathrm{bound}}$)},
  xmin=3, xmax=10,
  ymin=0, ymax=20,
]

%% Conll2003

\meanband{bblue}{(3,1.7)(4,2.0)(5,2.9)(6,4.2)(7,4.2)(8,4.5)(9,4.8)(10,4.7)}{
  (3,0)(4,0)(5,0)(6,0)(7,0)(8,0)(9,0)(10,0)
}{
  (3,0)(4,0)(5,0)(6,0)(7,0)(8,0)(9,0)(10,0)
}
\meanband[dashed]{bblue}{(3,0.1)(4,0.7)(5,1.9)(6,3.2)(7,3.9)(8,4.5)(9,5.1)(10,6.5)}{
  (3,0)(4,0)(5,0)(6,0)(7,0)(8,0)(9,0)(10,0)
}{
  (3,0)(4,0)(5,0)(6,0)(7,0)(8,0)(9,0)(10,0)
}

% Mark selected points (bblue)
\addplot[
  only marks,
  mark=*,
  mark size=1pt,
  color=bblue
] coordinates {
(3,1.7)(4,2.0)(5,2.9)(6,4.2)(7,4.2)(8,4.5)(9,4.8)(10,4.7) (3,0.1)(4,0.7)(5,1.9)(6,3.2)(7,3.9)(8,4.5)(9,5.1)(10,6.5)
};

%% ontoNotes

\meanband{ggreen}{(3,0.0)(4,2.5)(5,7.0)(6,10.5)(7,12.3)(8,15.7)(9,18.1)(10,19.3)}{
  (3,0)(4,0)(5,0)(6,0)(7,0)(8,0)(9,0)(10,0)
}{
  (3,0)(4,0)(5,0)(6,0)(7,0)(8,0)(9,0)(10,0)
}
\meanband[dashed]{ggreen}{(3,0.5)(4,2.1)(5,4.4)(6,8.3)(7,12.1)(8,15.1)(9,17.1)(10,17.7)}{
  (3,0)(4,0)(5,0)(6,0)(7,0)(8,0)(9,0)(10,0)
}{
  (3,0)(4,0)(5,0)(6,0)(7,0)(8,0)(9,0)(10,0)
}

% Mark selected points (ppurple)
\addplot[
  only marks,
  mark=square*,
  mark size=1pt,
  color=ggreen
] coordinates {
(3,0.0)(4,2.5)(5,7.0)(6,10.5)(7,12.3)(8,15.7)(9,18.1)(10,19.3)
(3,0.5)(4,2.1)(5,4.4)(6,8.3)(7,12.1)(8,15.1)(9,17.1)(10,17.7)
};

%% ace05

\meanband{rred}{(3,0.0)(4,1.5)(5,1.4)(6,1.9)(7,2.1)(8,2.3)(9,2.2)(10,2.1)}{
  (3,0)(4,0)(5,0)(6,0)(7,0)(8,0)(9,0)(10,0)
}{
  (3,0)(4,0)(5,0)(6,0)(7,0)(8,0)(9,0)(10,0)
}
\meanband[dashed]{rred}{(3,0.0)(4,2.8)(5,2.7)(6,2.8)(7,2.8)(8,3.0)(9,3.0)(10,3.0)}{
  (3,0)(4,0)(5,0)(6,0)(7,0)(8,0)(9,0)(10,0)
}{
  (3,0)(4,0)(5,0)(6,0)(7,0)(8,0)(9,0)(10,0)
}

% Mark selected points (rred)
\addplot[
  only marks,
  mark=triangle*,
  mark size=1pt,
  color=rred
] coordinates {
(3,0.0)(4,1.5)(5,1.4)(6,1.9)(7,2.1)(8,2.3)(9,2.2)(10,2.1)
(3,0.0)(4,2.8)(5,2.7)(6,2.8)(7,2.8)(8,3.0)(9,3.0)(10,3.0)
};

%% mee-en

\meanband{ppurple}{(3,0.2)(4,0.3)(5,0.4)(6,0.4)(7,0.4)(8,0.3)(9,0.3)(10,0.3)}{
  (3,0)(4,0)(5,0)(6,0)(7,0)(8,0)(9,0)(10,0)
}{
  (3,0)(4,0)(5,0)(6,0)(7,0)(8,0)(9,0)(10,0)
}
\meanband[dashed]{ppurple}{(3,0.2)(4,0.5)(5,0.6)(6,0.6)(7,0.7)(8,0.7)(9,0.7)(10,0.6)}{
  (3,0)(4,0)(5,0)(6,0)(7,0)(8,0)(9,0)(10,0)
}{
  (3,0)(4,0)(5,0)(6,0)(7,0)(8,0)(9,0)(10,0)
}

% Mark selected points (ppurple)
\addplot[
  only marks,
  mark=diamond*,
  mark size=1pt,
  color=ppurple
] coordinates {
(3,0.2)(4,0.3)(5,0.4)(6,0.4)(7,0.4)(8,0.3)(9,0.3)(10,0.3)
(3,0.2)(4,0.5)(5,0.6)(6,0.6)(7,0.7)(8,0.7)(9,0.7)(10,0.6)
};

% ================= BOTTOM LEFT =================
\nextgroupplot[
  title={Spurious Entity ($\rho_{\mathrm{hal}}$)},
  xmin=3, xmax=10,
  ymin=0, ymax=55,
  xlabel={Round},
  ylabel={Noise level},
]

%% Conll2003

\meanband{bblue}{(3,1.7)(4,1.8)(5,2.1)(6,4.7)(7,8.8)(8,11.1)(9,12.8)(10,14.8)}{
  (3,0)(4,0)(5,0)(6,0)(7,0)(8,0)(9,0)(10,0)(11,0)
}{
  (3,0)(4,0)(5,0)(6,0)(7,0)(8,0)(9,0)(10,0)(11,0)
}
\meanband[dashed]{bblue}{(3,2.0)(4,2.0)(5,2.5)(6,2.7)(7,3.4)(8,4.0)(9,4.3)(10,4.7)}{
  (3,0)(4,0)(5,0)(6,0)(7,0)(8,0)(9,0)(10,0)(11,0)
}{
  (3,0)(4,0)(5,0)(6,0)(7,0)(8,0)(9,0)(10,0)(11,0)
}

% Mark selected points (bblue)
\addplot[
  only marks,
  mark=*,
  mark size=1pt,
  color=bblue
] coordinates {
(3,1.7)(4,1.8)(5,2.1)(6,4.7)(7,8.8)(8,11.1)(9,12.8)(10,14.8) (3,2.0)(4,2.0)(5,2.5)(6,2.7)(7,3.4)(8,4.0)(9,4.3)(10,4.7)
};

%% ontoNotes

\meanband{ggreen}{(3,0.8)(4,1.7)(5,3.0)(6,4.2)(7,4.6)(8,5.4)(9,5.6)(10,5.8)}{
  (3,0)(4,0)(5,0)(6,0)(7,0)(8,0)(9,0)(10,0)(11,0)
}{
  (3,0)(4,0)(5,0)(6,0)(7,0)(8,0)(9,0)(10,0)(11,0)
}
\meanband[dashed]{ggreen}{(3,0.8)(4,1.6)(5,2.4)(6,3.0)(7,3.3)(8,4.0)(9,4.3)(10,4.2)}{
  (3,0)(4,0)(5,0)(6,0)(7,0)(8,0)(9,0)(10,0)(11,0)
}{
  (3,0)(4,0)(5,0)(6,0)(7,0)(8,0)(9,0)(10,0)(11,0)
}

% Mark selected points (ppurple)
\addplot[
  only marks,
  mark=square*,
  mark size=1pt,
  color=ggreen
] coordinates {
(3,0.8)(4,1.7)(5,3.0)(6,4.2)(7,4.6)(8,5.4)(9,5.6)(10,5.8)
(3,0.8)(4,1.6)(5,2.4)(6,3.0)(7,3.3)(8,4.0)(9,4.3)(10,4.2)
};

%% ace05

\meanband{rred}{(3,0.0)(4,16.7)(5,22.5)(6,28.3)(7,32.4)(8,35.7)(9,38.5)(10,41.3)}{
  (3,0)(4,0)(5,0)(6,0)(7,0)(8,0)(9,0)(10,0)(11,0)
}{
  (3,0)(4,0)(5,0)(6,0)(7,0)(8,0)(9,0)(10,0)(11,0)
}
\meanband[dashed]{rred}{(3,0.0)(4,14.4)(5,18.3)(6,20.5)(7,22.7)(8,25.7)(9,28.7)(10,30.4)}{
  (3,0)(4,0)(5,0)(6,0)(7,0)(8,0)(9,0)(10,0)(11,0)
}{
  (3,0)(4,0)(5,0)(6,0)(7,0)(8,0)(9,0)(10,0)(11,0)
}

% Mark selected points (rred)
\addplot[
  only marks,
  mark=triangle*,
  mark size=1pt,
  color=rred
] coordinates {
(3,0.0)(4,16.7)(5,22.5)(6,28.3)(7,32.4)(8,35.7)(9,38.5)(10,41.3)
(3,0.0)(4,14.4)(5,18.3)(6,20.5)(7,22.7)(8,25.7)(9,28.7)(10,30.4)
};

%% mee-en

\meanband{ppurple}{(3,23.3)(4,30.8)(5,35.3)(6,37.2)(7,38.0)(8,38.6)(9,39.3)(10,39.7)}{
  (3,0)(4,0)(5,0)(6,0)(7,0)(8,0)(9,0)(10,0)(11,0)
}{
  (3,0)(4,0)(5,0)(6,0)(7,0)(8,0)(9,0)(10,0)(11,0)
}
\meanband[dashed]{ppurple}{(3,27.4)(4,32.6)(5,35.9)(6,38.8)(7,41.5)(8,43.4)(9,44.4)(10,45.3)}{
  (3,0)(4,0)(5,0)(6,0)(7,0)(8,0)(9,0)(10,0)(11,0)
}{
  (3,0)(4,0)(5,0)(6,0)(7,0)(8,0)(9,0)(10,0)(11,0)
}

% Mark selected points (ppurple)
\addplot[
  only marks,
  mark=diamond*,
  mark size=1pt,
  color=ppurple
] coordinates {
(3,23.3)(4,30.8)(5,35.3)(6,37.2)(7,38.0)(8,38.6)(9,39.3)(10,39.7)
(3,27.4)(4,32.6)(5,35.9)(6,38.8)(7,41.5)(8,43.4)(9,44.4)(10,45.3)
};

% ================= BOTTOM RIGHT =================
\nextgroupplot[
  title={Entity Omission ($\rho_{\mathrm{om}}$)},
  xmin=3, xmax=10,
  ymin=0, ymax=65,
  xlabel={Round},
]

%% Conll2003

\meanband{bblue}{(3,0.5)(4,1.9)(5,3.9)(6,5.9)(7,6.7)(8,7.8)(9,8.4)(10,9.0)}{
  (3,0)(4,0)(5,0)(6,0)(7,0)(8,0)(9,0)(10,0)(11,0)
}{
  (3,0)(4,0)(5,0)(6,0)(7,0)(8,0)(9,0)(10,0)(11,0)
}
\meanband[dashed]{bblue}{(3,2.0)(4,7.1)(5,10.4)(6,11.7)(7,13.6)(8,16.1)(9,17.6)(10,20.2)}{
  (3,0)(4,0)(5,0)(6,0)(7,0)(8,0)(9,0)(10,0)(11,0)
}{
  (3,0)(4,0)(5,0)(6,0)(7,0)(8,0)(9,0)(10,0)(11,0)
}

% Mark selected points (bblue)
\addplot[
  only marks,
  mark=*,
  mark size=1pt,
  color=bblue
] coordinates {
(3,0.5)(4,1.9)(5,3.9)(6,5.9)(7,6.7)(8,7.8)(9,8.4)(10,9.0)  (3,2.0)(4,7.1)(5,10.4)(6,11.7)(7,13.6)(8,16.1)(9,17.6)(10,20.2)
};

%% ontoNotes

\meanband{ggreen}{(3,0.0)(4,4.8)(5,11.7)(6,15.2)(7,16.7)(8,20.2)(9,22.9)(10,24.4)}{
  (3,0)(4,0)(5,0)(6,0)(7,0)(8,0)(9,0)(10,0)(11,0)
}{
  (3,0)(4,0)(5,0)(6,0)(7,0)(8,0)(9,0)(10,0)(11,0)
}
\meanband[dashed]{ggreen}{(3,4.3)(4,9.6)(5,14.9)(6,21.2)(7,26.5)(8,31.6)(9,33.6)(10,33.7)}{
  (3,0)(4,0)(5,0)(6,0)(7,0)(8,0)(9,0)(10,0)(11,0)
}{
  (3,0)(4,0)(5,0)(6,0)(7,0)(8,0)(9,0)(10,0)(11,0)
}

% Mark selected points (ppurple)
\addplot[
  only marks,
  mark=square*,
  mark size=1pt,
  color=ggreen
] coordinates {
(3,0.0)(4,4.8)(5,11.7)(6,15.2)(7,16.7)(8,20.2)(9,22.9)(10,24.4)
(3,4.3)(4,9.6)(5,14.9)(6,21.2)(7,26.5)(8,31.6)(9,33.6)(10,33.7)
};

%% ace05

\meanband{rred}{(3,0.0)(4,17.5)(5,21.0)(6,26.2)(7,28.8)(8,30.0)(9,30.4)(10,30.4)}{
  (3,0)(4,0)(5,0)(6,0)(7,0)(8,0)(9,0)(10,0)(11,0)
}{
  (3,0)(4,0)(5,0)(6,0)(7,0)(8,0)(9,0)(10,0)(11,0)
}
\meanband[dashed]{rred}{(3,0.0)(4,22.8)(5,33.9)(6,40.3)(7,45.5)(8,47.7)(9,50.7)(10,53.9)}{
  (3,0)(4,0)(5,0)(6,0)(7,0)(8,0)(9,0)(10,0)(11,0)
}{
  (3,0)(4,0)(5,0)(6,0)(7,0)(8,0)(9,0)(10,0)(11,0)
}

% Mark selected points (rred)
\addplot[
  only marks,
  mark=triangle*,
  mark size=1pt,
  color=rred
] coordinates {
(3,0.0)(4,17.5)(5,21.0)(6,26.2)(7,28.8)(8,30.0)(9,30.4)(10,30.4)
(3,0.0)(4,22.8)(5,33.9)(6,40.3)(7,45.5)(8,47.7)(9,50.7)(10,53.9)
};

%% mee-en

\meanband{ppurple}{(3,13.6)(4,20.8)(5,24.4)(6,25.2)(7,25.3)(8,25.4)(9,26.2)(10,27.6)}{
  (3,0)(4,0)(5,0)(6,0)(7,0)(8,0)(9,0)(10,0)(11,0)
}{
  (3,0)(4,0)(5,0)(6,0)(7,0)(8,0)(9,0)(10,0)(11,0)
}
\meanband[dashed]{ppurple}{(3,28.5)(4,45.6)(5,52.4)(6,55.4)(7,57.7)(8,59.7)(9,61.2)(10,61.9)}{
  (3,0)(4,0)(5,0)(6,0)(7,0)(8,0)(9,0)(10,0)(11,0)
}{
  (3,0)(4,0)(5,0)(6,0)(7,0)(8,0)(9,0)(10,0)(11,0)
}

% Mark selected points (ppurple)
\addplot[
  only marks,
  mark=diamond*,
  mark size=1pt,
  color=ppurple
] coordinates {
(3,13.6)(4,20.8)(5,24.4)(6,25.2)(7,25.3)(8,25.4)(9,26.2)(10,27.6)
(3,28.5)(4,45.6)(5,52.4)(6,55.4)(7,57.7)(8,59.7)(9,61.2)(10,61.9)
};

\end{groupplot}

% ---- Define legend manually ----
\begin{scope}
\path (2,0) node {
\begin{tikzpicture}
\begin{axis}[
  hide axis,
  xmin=0, xmax=1,
  ymin=0, ymax=1,
  legend to name=sharedlegend,
  legend columns=1,
  legend style={
    draw=gray!40,
    fill=gray!5,
    rounded corners=2pt,
    inner sep=6pt,
    font=\small,
        cells={anchor=west},
    /tikz/every even column/.append style={column sep=0.8cm}
  }
]

\addlegendimage{ppurple,  mark=diamond*,  mark size=1.8pt}
\addlegendentry{MEE$_{EN}$} 

\addlegendimage{rred,  mark=triangle*,  mark size=1.8pt}
\addlegendentry{ACE05}

\addlegendimage{bblue,  mark=*,  mark size=1.5pt}
\addlegendentry{CoNLL03}

\addlegendimage{ggreen,  mark=square*,  mark size=1.5pt}
\addlegendentry{OntoNotes}

\addlegendimage{black, dashed}
\addlegendentry{\textsc{llm in the loop}}

\addlegendimage{black}
\addlegendentry{VALAA}
\end{axis}
\end{tikzpicture}
};
\end{scope}

% Shared legend on the right side of the figure
\node[anchor=west] at ($(group c2r1.north east)!0.5!(group  c2r2.south east)+(0.4cm,0)$)
    {\pgfplotslegendfromname{sharedlegend}};
% Shared legend centered below the whole figure
% \node[anchor=north] at ($(group c1r2.south west)!0.5!(group c2r2.south east)+(0,-1.0cm)$)
%     {\pgfplotslegendfromname{sharedlegend}};

\end{tikzpicture}}
    \caption{Evolution of four noise components over AL rounds for Qwen3.5-9B.}
    \label{fig:noise_over_round}
\end{figure*}
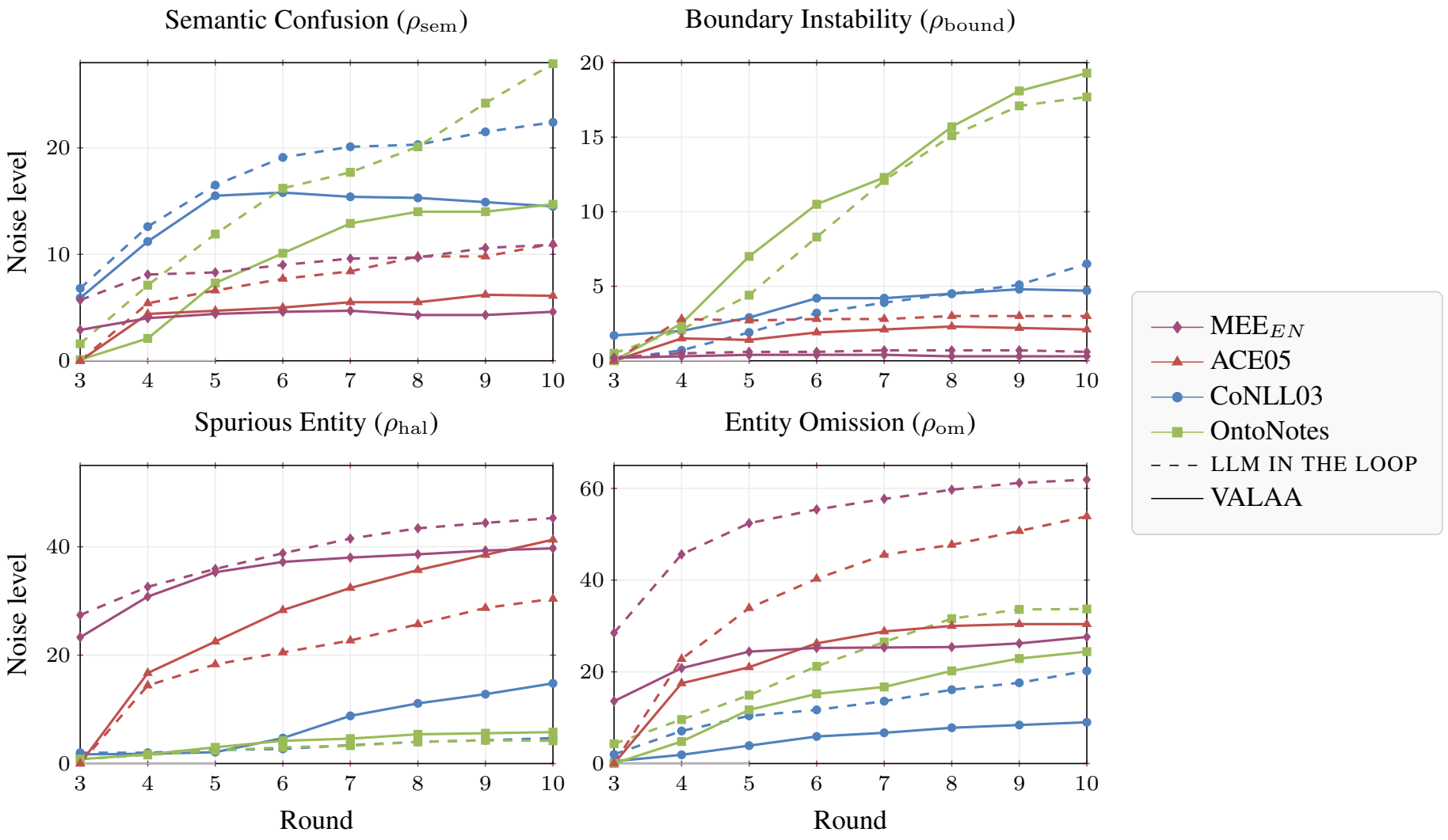

\subsection{Noise accumulation}
\label{sec:noise_accumulation}

Figure~\ref{fig:noise_over_round} illustrates the evolution of the four noise types defined in Section \ref{sec:noise} across AL rounds, providing a more fine-grained view of the LLM annotation errors across datasets. Overall, \textsc{VALAA} leads to lower noise accumulation than a standard AL framework across all four dimensions, directly reflecting the effectiveness of the proposed filtering mechanism. The results also show that the different types of errors do not have the same distribution across datasets. On the MEE$_{EN}$ dataset, LLM annotations are dominated by spurious entities and entity omissions, two particularly harmful sources of noise that compound across rounds and translate into the performance decline observed in Figure~\ref{fig:performance_over_round} for competing baselines. On OntoNotes, the LLM's primary weakness lies in span delimitation: it frequently identifies the correct entity type but fails to capture the correct boundaries. For CoNLL03, semantic confusion is the dominant error mode, in which the LLM correctly identifies entity spans but misassigns their categories. Across all settings, since the \textsc{validator} is learned on the target dataset, VALAA effectively mitigates these dataset-specific noise patterns, enabling both faster learning dynamics and superior final performance compared to competing approaches.

\subsection{Ablation study}

\addtolength{\tabcolsep}{5pt}
\begin{table}[t]
\centering
\begin{tabular}{cccc}
\toprule
% & & \textbf{MEE$_{EN}$} & \textbf{CoNLL03} \\
\textbf{Sentence-level} & \textbf{Span-Label}  &  \textbf{MEE$_{EN}$} & \textbf{CoNLL03}\\
\textbf{Context} & \textbf{Interaction}  \\ 
\midrule
\cmark & \xmark & 60.1 & 76.6 \\
\xmark & \cmark & 60.5 & 79.3 \\
\midrule
\cmark & \cmark & \textbf{60.8} & \textbf{79.6} \\
\bottomrule
\end{tabular}
\caption{\textbf{Ablation study on the main components of VALAA.} 
%\textbf{CLS}: Sentence-level Context; \textbf{SLI}: Span-Label Interaction.
\cmark{} indicates that the component is enabled. Results are reported for Qwen3.5-9B.}
\label{tab:ablation}
\end{table}
\addtolength{\tabcolsep}{-5pt}

To evaluate the contribution of each core component of VALAA, we conduct an ablation study on the representation strategies summarized in Table \ref{tab:ablation}. 
%Each variant systematically deactivates one or more components, the Span-Label Interaction (SLI) representation introduced in Section \ref{sec:hidden_rep} and the LLM uncertainty (LLMU) introduced in Section \ref{sec:llm_uncertainty}. Base refers to the \validator using only the CLS token as hidden representation.
%SONDES
The ablations isolate the effects of the CLS token, which provides Sentence-Level Context, and Span-Label Interaction (SLI) representation introduced in Section~\ref{sec:hidden_rep}, which offers local span-label representations. Results show that both CLS and SLI improve the full model's performance. SLI is the most consistently beneficial component, yielding gains of +0.4 on MEE$_{EN}$ and +2.7 on CoNLL03, which shows that span-label-aware representations are a robust improvement over the vanilla CLS baseline.  Overall, the full SLI+CLS combination is justified and improves the overall performance, particularly for complex, fine-grained ED and NER settings like MEE$_{EN}$ and CoNLL03.

\subsection{Validator performance}\label{sec:validator_performance}

To further understand the impact of the \validator in the AL selection process, we analyze the performance of the LLM annotations on the 50 sample elements introduced in each AL round. Table \ref{tab:tc-rounds} shows that the samples selected by the \validator are consistently of better quality than those selected by the AL baseline, with performance gains of 12.0 and 24.9 points on average for CoNLL03 and MEE$_{EN}$. More importantly, the quality of new sample sets remains more stable across rounds, whereas \textsc{llm in the loop} sees a decrease in the quality of its sample set across rounds. This result supports the VALAA selection strategy and suggests that the LLM's failure modes do not shift as the pool evolves. This absence of domain drift provides empirical justification for the \validator's one-time initialization. 

\begin{table}[htb]
  \centering
  \small
  \setlength{\tabcolsep}{6pt}
  \begin{tabular}{@{}l cccccccc c@{}}
    \toprule
    & \multicolumn{8}{c}{\textbf{Round}} & \\
    \cmidrule(lr){2-9}
    \textbf{Method} & 3 & 4 & 5 & 6 & 7 & 8 & 9 & 10 & Avg. \\
    \midrule
    %% ------------------------------ MEE-EN ------------------------------
   \multicolumn{10}{@{}l}{\textit{MEE$_{EN}$}} \\[1pt]
    \textsc{llm in the loop}     & 41.2 & 30.1 & 30.7 & 27.2 & 22.6 & 26.2 & 24.2 & 29.6 & 29.0 \\
    \textsc{VALAA} & \textbf{53.1} & \textbf{46.3} & \textbf{46.8} & \textbf{56.1}
                     & \textbf{59.9} & \textbf{63.8} & \textbf{55.6} & \textbf{49.6} & \textbf{53.9} \\
    %\gain{$\Delta$}  & \gain{+11.9} & \gain{+16.2} & \gain{+16.1} & \gain{+28.9}     & \gain{+37.3} & \gain{+37.6} & \gain{+31.4} & \gain{+20.0} & \gain{\textbf{+24.9}} \\
    \midrule
    %% ----------------------------- CoNLL-2003 ----------------------------
    \multicolumn{10}{@{}l}{\textit{CoNLL03}} \\[1pt]
    \textsc{llm in the loop}     & 29.1 & 47.9 & 39.3 & 52.4 & 55.7 & 56.8 & 42.4 & 42.2 & 45.7 \\
    \textsc{VALAA} & \textbf{45.3} & \textbf{60.4} & \textbf{48.1} & \textbf{58.6}
                     & \textbf{60.9} & \textbf{60.1} & \textbf{66.4} & \textbf{62.2} & \textbf{57.8} \\
    %\gain{$\Delta$}  & \gain{+16.2} & \gain{+12.5} & \gain{+8.8}  & \gain{+6.2}      & \gain{+5.2}  & \gain{+3.3}  & \gain{+24.0} & \gain{+20.0} & \gain{\textbf{+12.0}} \\
    \bottomrule
  \end{tabular}
  \caption{F1-score (\%) of the LLM annotations on the selected samples per round, on MEE$_{EN}$ and CoNLL03. Best result per round in \textbf{bold}.
  %$\Delta$ is the gain of the Validator over the LLM baseline.
  }
  \label{tab:tc-rounds}
  
\end{table}

\subsection{Equal annotation comparison}\label{sec:equal}

The methodology of VALAA presented in Section \ref{sec:valaa_al} shows that our method leads to more data points being annotated by the LLM than its counterparts, since it filters out some annotations. We determined that \textsc{VALAA} uses, on average, 1.26, 1.51, 1.86, and 2.54 times more annotation budget than other methods for ACE05, CoNLL03, MEE$_{EN}$, and OntoNotes, respectively, leading to an increase in annotation time of at most 50 seconds. For a fair comparison, we investigate the impact of providing more data points to other baselines. Results in Table~\ref{tab:annotation_budget} show that matching the annotation budget of VALAA actually decreases the overall performance of competing methods, which can be  attributed to an increase in noisy annotations and the inability of these methods to properly reduce noise accumulation.

\addtolength{\tabcolsep}{3pt}
\begin{table}[H]
\centering
\begin{tabular}{llccccc}
\toprule
\textbf{Method} & & \textbf{MEE$_{EN}$} & \textbf{ACE05} & \textbf{CoNLL03} & \textbf{OntoNotes} & \textbf{Avg.}\\
\midrule
\rowcolor{gray!15}
\textsc{VALAA}  & & 60.8 & 48.7 & 79.6 & 63.0 & 63.0 \\

\midrule
\multirow{3}{*}{\textsc{llm in the loop}}
  & Base     & 56.9 & 46.0 & 74.7 & 60.6 & 59.6 \\
  & Equal    & 53.0 & 48.2 & 73.7 & 61.7 & 59.2 \\
  & $\Delta$ & -3.9 & +2.2 & -1.0 & +1.1 & -0.4 \\
\midrule
\multirow{3}{*}{\textsc{llmaaa}}
  & Base     & 57.0 & 47.5 & 77.0 & 62.6 & 61.0 \\
  & Equal    & 54.1 & 48.2 & 75.7 & 62.7 & 60.2 \\
  & $\Delta$ & -2.9 & +0.7 & -1.3 & +0.1 & -0.8 \\
\bottomrule
\end{tabular}
%\caption{Results are reported for Qwen3.5-9B.}
\caption{Performance under matched LLM annotation budgets using Qwen3.5-9B. \textbf{Base} denotes each baseline's original budget; \textbf{Equal} matches the number of samples annotated by the LLM for VALAA. $\Delta$ reports the F1-score (\%) change from Base to Equal, and \textbf{Avg.} is the mean across the four datasets.}
\label{tab:annotation_budget}
\end{table}
\addtolength{\tabcolsep}{-3pt}

% \begin{table*}[t]
%     \centering
%     \begin{tabular*}{\textwidth}{@{\extracolsep{\fill}}llcccccc@{}}
%         \toprule
%         & & \multicolumn{3}{c}{\textbf{MEE-EN}} & \multicolumn{3}{c}{\textbf{CoNLL-2003}} \\
%         \cmidrule{3-5} \cmidrule{6-8}
%         \textbf{LLM} & \textbf{Method}
%         & \textbf{TI} & \textbf{TC} & \textbf{EI}
%         & \textbf{P} & \textbf{R} & \textbf{F1} \\
%         \midrule
%         \multirow{3}{*}{Qwen3.5-9B}
%         & \textsc{llm in the loop} & 59.3 & 55.1 & 60.2 & 76.8 & 79.7 & 78.2 \\
%         & \textsc{llmaaa}         & 60.0 & 55.8 & 60.9 & 75.4 & 78.9 & 77.1 \\
%         & \textsc{VALAA}                   & 63.7 & 60.7 & 65.1 & 81.7 & 78.9 & 80.3 \\
%         \bottomrule
%     \end{tabular*}
%     \caption{Results when using least confidence as sampling method}
%     \label{tab:different_sampling_methods}
    
% \end{table*}

\section{Conclusion and Perspectives}
%In this work, we introduced VALAA, a novel LLM-based AL framework for sequence labeling that leverages a learned \validator to filter unreliable LLM annotations in a principled and interpretable way. We further propose a decomposition of annotation noise into four dimensions to better evaluate LLM failure modes. We expect that this evaluation framework will help better understand LLM shortcomings in sequence labeling tasks. 
%Extensive experiments across NER and ED datasets and several open-weight LLMs show that VALAA outperforms existing AL baselines while limiting noise accumulation. We also show how it helps selected annotations across rounds and scales to higher performance when using stronger LLM as annotator, making it the strongest AL baseline for sequence labeling tasks. 

%SONDES

We introduced VALAA, an LLM-based AL framework that learns to assess annotation reliability before incorporating LLM-generated labels into the training set. Trained using only the initial human-labeled seed set, its encoder-based \validator combines sentence-level context with span-label interactions to filter unreliable annotations without requiring additional human supervision.

Experiments across two information extraction tasks, four datasets, and three open-weight LLMs show that VALAA consistently improves over the evaluated LLM-based AL baselines. Comparisons under matched annotation budgets further indicate that these gains cannot be explained solely by the larger number of samples annotated by the LLM. Our analysis of four annotation error dimensions reveals dataset-specific noise patterns and reductions in several noise components across AL rounds.

These findings highlight annotation reliability as a key complement to informativeness in LLM-based AL. Future work could explore the adaptation of the \validator according to the selected annotations and targeted reannotation of rejected predictions to improve the trade-off between annotation quality, coverage, and computational cost.

\bibliographystyle{splncs04}
\bibliography{custom}

@inproceedings{ahn-2006-stages,
    title = "The stages of event extraction",
    author = "Ahn, David",
    editor = "Boguraev, Branimir  and
      Mu{\~n}oz, Rafael  and
      Pustejovsky, James",
    booktitle = "Proceedings of the Workshop on Annotating and Reasoning about Time and Events",
    x_month = jul,
    year = "2006",
    address = "Sydney, Australia",
    publisher = "Association for Computational Linguistics",
    x_url = "https://aclanthology.org/W06-0901/",
    pages = "1--8"
}

@inproceedings{10.5555/1619410.1619452,
author = {Culotta, Aron and McCallum, Andrew},
title = {Reducing labeling effort for structured prediction tasks},
year = {2005},
isbn = {157735236x},
publisher = {AAAI Press},
booktitle = {Proceedings of the 20th National Conference on Artificial Intelligence - Volume 2},
pages = {746–751},
numpages = {6},
location = {Pittsburgh, Pennsylvania},
series = {AAAI'05}
}

@techreport{settles2009active,
  title={Active learning literature survey},
  author={Settles, Burr},
  year={2009},
  institution={University of Wisconsin-Madison Department of Computer Sciences}
}

@inproceedings{loshchilov2019,
  author       = {Ilya Loshchilov and
                  Frank Hutter},
  title        = {Decoupled {W}eight {D}ecay {R}egularization},
  booktitle    = {7th International Conference on Learning Representations, {ICLR} 2019,
                  New Orleans, LA, USA, May 6-9, 2019},
  year         = {2019},
}

@inproceedings{merdjanovska-etal-2024-noisebench,
    title = "Noise{B}ench: {B}enchmarking the {I}mpact of {R}eal {L}abel {N}oise on {N}amed {E}ntity {R}ecognition",
    author = "Merdjanovska, Elena  and
      Aynetdinov, Ansar  and
      Akbik, Alan",
    editor = "Al-Onaizan, Yaser  and
      Bansal, Mohit  and
      Chen, Yun-Nung",
    booktitle = "Proceedings of the 2024 Conference on Empirical Methods in Natural Language Processing",
    x_month = nov,
    year = "2024",
    address = "Miami, Florida, USA",
    publisher = "Association for Computational Linguistics",
    x_url = "https://aclanthology.org/2024.emnlp-main.1011/",
    x_doi = "10.18653/v1/2024.emnlp-main.1011",
    pages = "18182--18198"
}

@inproceedings{chinchor-sundheim-1993-muc,
    title = "{MUC}-5 {E}valuation {M}etrics",
    author = "Chinchor, Nancy  and
      Sundheim, Beth",
    booktitle = "Fifth Message Understanding Conference ({MUC}-5)",
    address = {Baltimore, Maryland},
    x_month = aug,
    year = 1993,
    x_url = "https://aclanthology.org/M93-1007/"
}

@inproceedings{xiongcan,
  title={Can {LLM}s {E}xpress {T}heir {U}ncertainty? {A}n {E}mpirical {E}valuation of {C}onfidence {E}licitation in {LLM}s},
  author={Xiong, Miao and Hu, Zhiyuan and Lu, Xinyang and LI, YIFEI and Fu, Jie and He, Junxian and Hooi, Bryan},
  year = {2024},
  booktitle={The Twelfth International Conference on Learning Representations}
}

@inproceedings{lidividemix,
  title={Divide{M}ix: {L}earning with {N}oisy {L}abels as {S}emi-supervised {L}earning},
  author={Li, Junnan and Socher, Richard and Hoi, Steven CH},
  booktitle={International Conference on Learning Representations},
  year=2020
}

@inproceedings{ren2018learning,
  title={Learning to reweight examples for robust deep learning},
  author={Ren, Mengye and Zeng, Wenyuan and Yang, Bin and Urtasun, Raquel},
  booktitle={International conference on machine learning},
  pages={4334--4343},
  year={2018},
  organization={PMLR}
}

@inproceedings{xiao-etal-2023-freeal,
    title = "Free{AL}: {T}owards {H}uman-{F}ree {A}ctive {L}earning in the {E}ra of {L}arge {L}anguage {M}odels",
    author = "Xiao, Ruixuan  and
      Dong, Yiwen  and
      Zhao, Junbo  and
      Wu, Runze  and
      Lin, Minmin  and
      Chen, Gang  and
      Wang, Haobo",
    editor = "Bouamor, Houda  and
      Pino, Juan  and
      Bali, Kalika",
    booktitle = "Proceedings of the 2023 Conference on Empirical Methods in Natural Language Processing",
    x_month = dec,
    year = "2023",
    address = "Singapore",
    publisher = "Association for Computational Linguistics",
    x_url = "https://aclanthology.org/2023.emnlp-main.896/",
    x_doi = "10.18653/v1/2023.emnlp-main.896",
    pages = "14520--14535"
}

@inproceedings{10.1007/978-981-97-5501-1_30,
author = {Ming, Xuran and Li, Shoubin and Li, Mingyang and He, Lvlong and Wang, Qing},
title = {Auto{L}abel: {A}utomated {T}extual {D}ata {A}nnotation {M}ethod {B}ased on {A}ctive {L}earning and {L}arge {L}anguage {M}odel},
year = {2024},
isbn = {978-981-97-5500-4},
publisher = {Springer-Verlag},
address = {Berlin, Heidelberg},
x_url = {https://doi.org/10.1007/978-981-97-5501-1_30},
x_doi = {10.1007/978-981-97-5501-1_30},
booktitle = {Knowledge Science, Engineering and Management: 17th International Conference, KSEM 2024, Birmingham, UK, August 16–18, 2024, Proceedings, Part IV},
pages = {400–411},
numpages = {12},
location = {Birmingham, United Kingdom}
}

@inproceedings{gligoric-etal-2025-unconfident,
    title = "Can {U}nconfident {LLM} {A}nnotations {B}e {U}sed for {C}onfident {C}onclusions?",
    author = "Gligori{\'c}, Kristina  and
      Zrnic, Tijana  and
      Lee, Cinoo  and
      Cand{\`e}s, Emmanuel  and
      Jurafsky, Dan",
    editor = "Chiruzzo, Luis  and
      Ritter, Alan  and
      Wang, Lu",
    booktitle = "Proceedings of the 2025 Conference of the Nations of the Americas Chapter of the Association for Computational Linguistics: Human Language Technologies (Volume 1: Long Papers)",
    x_month = apr,
    year = "2025",
    address = "Albuquerque, New Mexico",
    publisher = "Association for Computational Linguistics",
    x_url = "https://aclanthology.org/2025.naacl-long.179/",
    x_doi = "10.18653/v1/2025.naacl-long.179",
    pages = "3514--3533",
    ISBN = "979-8-89176-189-6"
}

@article{zhan2022comparativesurveydeepactive,
      title={A Comparative Survey of Deep Active Learning}, 
      author={Xueying Zhan and Qingzhong Wang and Kuan-hao Huang and Haoyi Xiong and Dejing Dou and Antoni B. Chan},
      year={2022},
      journal={arXiv:2203.13450},
      archivePrefix={arXiv},
      primaryClass={cs.LG},
      x_url={https://arxiv.org/abs/2203.13450}, 
}

@article{li2024survey,
  title={A survey on deep active learning: {R}ecent advances and new frontiers},
  author={Li, Dongyuan and Wang, Zhen and Chen, Yankai and Jiang, Renhe and Ding, Weiping and Okumura, Manabu},
  journal={IEEE Transactions on Neural Networks and Learning Systems},
  volume={36},
  number={4},
  pages={5879--5899},
  year={2024},
  publisher={IEEE}
}

@inproceedings{du2019gradient,
  title={Gradient descent finds global minima of deep neural networks},
  author={Du, Simon and Lee, Jason and Li, Haochuan and Wang, Liwei and Zhai, Xiyu},
  booktitle={International conference on machine learning},
  pages={1675--1685},
  year={2019},
  organization={PMLR}
}

@article{dunivin2026self,
  title={Self-reflection in {A}utomated {Q}ualitative {C}oding: {I}mproving {T}ext {A}nnotation through {S}econdary {LLM} {C}ritique},
  author={Dunivin, Zackary Okun and Noori, Mobina and Frey, Seth and Atkinson, Curtis},
  journal={arXiv preprint arXiv:2601.09905},
  year={2026}
}

@inproceedings{ye2025calibrating,
  title={Calibrating {P}re-trained {L}anguage {C}lassifiers on {LLM}-generated {N}oisy {L}abels via {I}terative {R}efinement},
  author={Ye, Liqin and Shah, Agam and Zhang, Chao and Chava, Sudheer},
  booktitle={Proceedings of the 31st ACM SIGKDD Conference on Knowledge Discovery and Data Mining V. 2},
  pages={3598--3609},
  year={2025}
}

@misc{qwenteam2026qwen35omnitechnicalreport,
      title={Qwen3.5-Omni Technical Report}, 
      author={Qwen Team},
      year={2026},
      eprint={2604.15804},
      archivePrefix={arXiv},
      primaryClass={cs.CL},
      x_url={https://arxiv.org/abs/2604.15804}, 
}

@misc{gemmateam2026gemma4technicalreport,
      title={Gemma 4 Technical Report}, 
      author={Gemma Team and others},
      year={2026},
      eprint={2607.02770},
      archivePrefix={arXiv},
      primaryClass={cs.CL},
      x_url={https://arxiv.org/abs/2607.02770}, 
}

@inproceedings{huang2024textee,
  title={Text{EE}: {B}enchmark, {R}eevaluation, {R}eflections, and {F}uture {C}hallenges in {E}vent {E}xtraction},
  author={Huang, Kuan-Hao and Hsu, I-Hung and Parekh, Tanmay and Xie, Zhiyu and Zhang, Zixuan and Natarajan, Prem and Chang, Kai-Wei and Peng, Nanyun and Ji, Heng},
  booktitle={ACL (Findings)},
  year={2024}
}

@article{paszke2019pytorch,
  title={Pytorch: {A}n imperative style, high-performance deep learning library},
  author={Paszke, Adam and Gross, Sam and Massa, Francisco and Lerer, Adam and Bradbury, James and Chanan, Gregory and Killeen, Trevor and Lin, Zeming and Gimelshein, Natalia and Antiga, Luca and others},
  journal={Advances in neural information processing systems},
  volume={32},
  year={2019}
}

@inproceedings{pouran-ben-veyseh-etal-2022-mee,
    title = "{MEE}: {A} {N}ovel {M}ultilingual {E}vent {E}xtraction {D}ataset",
    author = "Pouran Ben Veyseh, Amir  and
      Ebrahimi, Javid  and
      Dernoncourt, Franck  and
      Nguyen, Thien",
    editor = "Goldberg, Yoav  and
      Kozareva, Zornitsa  and
      Zhang, Yue",
    booktitle = "Proceedings of the 2022 Conference on Empirical Methods in Natural Language Processing",
    x_month = dec,
    year = "2022",
    address = "Abu Dhabi, United Arab Emirates",
    publisher = "Association for Computational Linguistics",
    x_url = "https://aclanthology.org/2022.emnlp-main.652/",
    x_doi = "10.18653/v1/2022.emnlp-main.652",
    pages = "9603--9613"
}

@inproceedings{Doddington04ace,
  author       = {George R. Doddington and
                  Alexis Mitchell and
                  Mark A. Przybocki and
                  Lance A. Ramshaw and
                  Stephanie M. Strassel and
                  Ralph M. Weischedel},
  title        = {The {A}utomatic {C}ontent {E}xtraction ({ACE}) {P}rogram - {T}asks, {D}ata, and {E}valuation},
  booktitle    = {Proceedings of the Fourth International Conference on Language Resources
                  and Evaluation (LREC)},
  x_url          = {http://www.lrec-conf.org/proceedings/lrec2004/summaries/5.htm},
  year         = {2004},
}

@misc{weischedel2009ontonotes,
  title={Onto{N}otes {R}elease 3.0},
  author={Weischedel, Ralph and Pradhan, Sameer and Ramshaw, Lance and Kaufman, Jeff and Franchini, Michelle and El-Bachouti, Mohammed and Xue, Nianwen and Palmer, Martha and Marcus, Mitchell and Taylor, Ann and others},
  year={2009}
}

@inproceedings{tjong-kim-sang-de-meulder-2003-introduction,
    title = "Introduction to the {C}o{NLL}-2003 {S}hared {T}ask: {L}anguage-{I}ndependent {N}amed {E}ntity {R}ecognition",
    author = "Tjong Kim Sang, Erik F.  and
      De Meulder, Fien",
    booktitle = "Proceedings of the Seventh Conference on Natural Language Learning at {HLT}-{NAACL} 2003",
    year = "2003",
    x_url = "https://aclanthology.org/W03-0419/",
    pages = "142--147"
}

@inproceedings{hedeberta,
  title={{De{BERT}a: {D}ecoding-enhanced {BERT} with {D}isentangled {A}ttention}},
  author={He, Pengcheng and Liu, Xiaodong and Gao, Jianfeng and Chen, Weizhu},
  booktitle={International Conference on Learning Representations},
  year=2020
}

@article{brown2020language,
  title={Language models are few-shot learners},
  author={Brown, Tom and Mann, Benjamin and Ryder, Nick and Subbiah, Melanie and Kaplan, Jared D and Dhariwal, Prafulla and Neelakantan, Arvind and Shyam, Pranav and Sastry, Girish and Askell, Amanda and others},
  journal={Advances in neural information processing systems},
  volume={33},
  pages={1877--1901},
  year={2020}
}

@article{Qi_Yang_Lu_Guo_Enticott_Liu_Du_2026, title={Next {G}eneration {A}ctive {L}earning: {M}ixture of {LLM}s in the {L}oop}, volume={40}, x_url={https://ojs.aaai.org/index.php/AAAI/article/view/39678}, x_doi={10.1609/aaai.v40i29.39678}, abstractNote={With the rapid advancement and strong generalization capabilities of large language models (LLMs), they have been increasingly incorporated into the active learning pipelines as annotators to reduce annotation costs. However, considering the annotation quality, labels generated by LLMs often fall short of real-world applicability. To address this, we propose a novel active learning framework, Mixture of LLMs in the Loop Active Learning, replacing human annotators with labels generated through a Mixture-of-LLMs-based annotation model, aimed at enhancing LLM-based annotation robustness by aggregating the strengths of multiple LLMs. To further mitigate the impact of the noisy labels, we introduce annotation discrepancy and negative learning to identify the unreliable annotations and enhance learning effectiveness. Extensive experiments demonstrate that our framework achieves performance comparable to human annotation and consistently outperforms single-LLM baselines and other LLM-ensemble-based approaches. Moreover, our framework is built on lightweight LLMs, enabling it to operate fully on local machines in real-world applications.}, number={29}, journal={Proceedings of the AAAI Conference on Artificial Intelligence}, author={Qi, Yuanyuan and Yang, Xiaohao and Lu, Jueqing and Guo, Guoxiang and Enticott, Joanne and Liu, Gang and Du, Lan}, year={2026}, x_month={Mar.}, pages={24909-24917} }

@article{10.1162/TACL.a.63,
    author = {Bayer, Markus and Lutz, Justin and Reuter, Christian},
    title = {Active{LLM}: {L}arge {L}anguage {M}odel-{B}ased {A}ctive {L}earning for {T}extual {F}ew-{S}hot {S}cenarios},
    journal = {Transactions of the Association for Computational Linguistics},
    volume = {14},
    pages = {1-22},
    year = {2026},
    x_month = {01},
    issn = {2307-387X},
    x_doi = {10.1162/TACL.a.63},
    x_url = {https://doi.org/10.1162/TACL.a.63},
    eprint = {https://direct.mit.edu/tacl/article-pdf/doi/10.1162/TACL.a.63/2574429/tacl.a.63.pdf},
}

@inproceedings{xia-etal-2025-selection,
    title = "From {S}election to {G}eneration: {A} {S}urvey of {LLM}-based {A}ctive {L}earning",
    author = "Xia, Yu  and
      Mukherjee, Subhojyoti  and
      Xie, Zhouhang  and
      Wu, Junda  and
      Li, Xintong  and
      Aponte, Ryan  and
      Lyu, Hanjia  and
      Barrow, Joe  and
      Chen, Hongjie  and
      Dernoncourt, Franck  and
      Kveton, Branislav  and
      Yu, Tong  and
      Zhang, Ruiyi  and
      Gu, Jiuxiang  and
      Ahmed, Nesreen K.  and
      Wang, Yu  and
      Chen, Xiang  and
      Deilamsalehy, Hanieh  and
      Kim, Sungchul  and
      Hu, Zhengmian  and
      Zhao, Yue  and
      Lipka, Nedim  and
      Yoon, Seunghyun  and
      Huang, Ting-Hao Kenneth  and
      Wang, Zichao  and
      Mathur, Puneet  and
      Pal, Soumyabrata  and
      Mukherjee, Koyel  and
      Zhang, Zhehao  and
      Park, Namyong  and
      Nguyen, Thien Huu  and
      Luo, Jiebo  and
      Rossi, Ryan A.  and
      McAuley, Julian",
    editor = "Che, Wanxiang  and
      Nabende, Joyce  and
      Shutova, Ekaterina  and
      Pilehvar, Mohammad Taher",
    booktitle = "Proceedings of the 63rd Annual Meeting of the Association for Computational Linguistics (Volume 1: Long Papers)",
    x_month = jul,
    year = "2025",
    address = "Vienna, Austria",
    publisher = "Association for Computational Linguistics",
    x_url = "https://aclanthology.org/2025.acl-long.708/",
    x_doi = "10.18653/v1/2025.acl-long.708",
    pages = "14552--14569",
    ISBN = "979-8-89176-251-0"
}

@inproceedings{azeemi-etal-2026-language,
    title = "Language {M}odel-{D}riven {D}ata {P}runing {E}nables {E}fficient {A}ctive {L}earning",
    author = "Azeemi, Abdul Hameed  and
      Qazi, Ihsan Ayyub  and
      Raza, Agha Ali",
    editor = "Demberg, Vera  and
      Inui, Kentaro  and
      Marquez, Llu{\'i}s",
    booktitle = "Findings of the {A}ssociation for {C}omputational {L}inguistics: {EACL} 2026",
    x_month = mar,
    year = "2026",
    address = "Rabat, Morocco",
    publisher = "Association for Computational Linguistics",
    x_url = "https://aclanthology.org/2026.findings-eacl.229/",
    x_doi = "10.18653/v1/2026.findings-eacl.229",
    pages = "4373--4392",
    ISBN = "979-8-89176-386-9"
}

@inproceedings{NEURIPS2024_72de9826,
 author = {Werner, Thorben and Burchert, Johannes and Stubbemann, Maximilian and Schmidt-Thieme, Lars},
 booktitle = {Advances in Neural Information Processing Systems},
 x_doi = {10.52202/079017-2009},
 editor = {A. Globerson and L. Mackey and D. Belgrave and A. Fan and U. Paquet and J. Tomczak and C. Zhang},
 pages = {62875--62911},
 publisher = {Curran Associates, Inc.},
 title = {A {C}ross-{D}omain {B}enchmark for {A}ctive {L}earning},
 x_url = {https://proceedings.neurips.cc/paper_files/paper/2024/file/72de9826cfe582e175520f404eaad473-Paper-Datasets_and_Benchmarks_Track.pdf},
 volume = {37},
 year = {2024}
}

@article{10.1145/3472291,
author = {Ren, Pengzhen and Xiao, Yun and Chang, Xiaojun and Huang, Po-Yao and Li, Zhihui and Gupta, Brij B. and Chen, Xiaojiang and Wang, Xin},
title = {A {S}urvey of {D}eep {A}ctive {L}earning},
year = {2021},
issue_date = {December 2022},
publisher = {Association for Computing Machinery},
address = {New York, NY, USA},
volume = {54},
number = {9},
issn = {0360-0300},
x_url = {https://doi.org/10.1145/3472291},
x_doi = {10.1145/3472291},
journal = {ACM Comput. Surv.},
x_month = oct,
articleno = {180},
numpages = {40}
}

@inproceedings{rouzegar2024enhancing,
  title={Enhancing {T}ext {C}lassification through {LLM}-{D}riven {A}ctive {L}earning and {H}uman {A}nnotation},
  author={Rouzegar, Hamidreza and Makrehchi, Masoud},
  booktitle={Proceedings of the 18th Linguistic Annotation Workshop (LAW-XVIII)},
  pages={98--111},
  year={2024}
}

@inproceedings{zhang2023llmaaa,
  title={{LLM}a{AA}: {M}aking {L}arge {L}anguage {M}odels as {A}ctive {A}nnotators},
  author={Zhang, Ruoyu and Li, Yanzeng and Ma, Yongliang and Zhou, Ming and Zou, Lei},
  booktitle={Findings of the Association for Computational Linguistics: EMNLP 2023},
  pages={13088--13103},
  year={2023}
}

@inproceedings{kholodna2024llms,
  title={{LLMs} in the Loop: {L}everaging Large Language Model Annotations for Active Learning in Low-Resource Languages},
  author={Kholodna, Nataliia and Julka, Sahib and Khodadadi, Mohammad and Gumus, Muhammed Nurullah and Granitzer, Michael},
  booktitle={Joint European Conference on Machine Learning and Knowledge Discovery in Databases},
  pages={397--412},
  year={2024},
  organization={Springer}
}

@inproceedings{qian-etal-2024-ape,
    title = "{APE}: {A}ctive {L}earning-based {T}ooling for {F}inding {I}nformative {F}ew-shot {E}xamples for {LLM}-based {E}ntity {M}atching",
    author = "Qian, Kun  and
      Sang, Yisi  and
      Bayat{\textdagger}, Farima  and
      Belyi, Anton  and
      Chu, Xianqi  and
      Govind, Yash  and
      Khorshidi, Samira  and
      Khot, Rahul  and
      Luna, Katherine  and
      Nikfarjam, Azadeh  and
      Qi, Xiaoguang  and
      Wu, Fei  and
      Zhang, Xianhan  and
      Li, Yunyao",
    editor = "Dragut, Eduard  and
      Li, Yunyao  and
      Popa, Lucian  and
      Vucetic, Slobodan  and
      Srivastava, Shashank",
    booktitle = "Proceedings of the Fifth Workshop on Data Science with Human-in-the-Loop (DaSH 2024)",
    x_month = jun,
    year = "2024",
    address = "Mexico City, Mexico",
    publisher = "Association for Computational Linguistics",
    x_url = "https://aclanthology.org/2024.dash-1.1/",
    x_doi = "10.18653/v1/2024.dash-1.1",
    pages = "1--3"
}

\clearpage

\end{document}